\documentclass{dukecei}
\usepackage[utf8]{inputenc}
\usepackage{microtype}
\usepackage{array,longtable}
\usepackage{float,placeins,needspace}
\newcommand{\ind}{\mathbf{1}}

\title{TimeCanary: Randomized Training Data Attribution for Time Series Foundation Models}
\author{Weijia Han$^{1}$, Lisha Qu$^{1}$, Zhixu Du$^{2}$, Hai Helen Li$^{3}$, Yiran Chen$^{3}$\\[1em]
  \normalsize $^{1}$University of Washington (uw.edu)\\
  \normalsize $^{2}$Duke University (ece.duke.edu)\\
  \normalsize $^{3}$Duke University (duke.edu)}
\hypersetup{pdftitle={TimeCanary: Randomized Training Data Attribution for Time Series Foundation Models},
  pdfauthor={Weijia Han, Lisha Qu, Zhixu Du, Hai Helen Li, Yiran Chen},
  pdfsubject={arXiv preprint},
  pdfkeywords={time series foundation models, training data attribution, randomization inference}}
\begin{document}
\maketitle
\thispagestyle{firstpagestyle}
\begin{abstract}
Time series foundation models reuse large data collections, making the provenance of their forecasting ability increasingly difficult to assess.
For data owners, accurate forecasts alone provide little evidence that a model learned from their released series.
We introduce \textbf{TimeCanary}, a framework that randomly assigns secret marks before data release and tests whether training produces a preference for the assigned marks.
A paired training design removes additive differences in mark difficulty shared across models, while diagnostic checks distinguish an attribution result from an unexplained score advantage.
Controlled continued-pretraining experiments demonstrate key-specific attribution across forecasting architectures and reveal its dependence on training exposure, reference matching, and forecasting cost.
These findings make training-data provenance experimentally testable alongside forecasting performance.
\end{abstract}
\section{Introduction}\label{sec:intro}
Forecasting models increasingly serve as reusable infrastructure rather than models fitted to a single dataset. A pretrained forecaster can be applied to an electricity demand series, a weather record, or an industrial sensor stream with little task-specific training. These applications depend on forecasts of genuinely unseen outcomes. They also depend on the organizations that collect and maintain the underlying records. The rise of time series foundation models (TSFMs) connects these two concerns: the same public collections that enable broad pretraining often remain central to evaluation \citep{ansari2024chronos,das2024timesfm,woo2024moirai,cohen2025toto}.

This reuse makes the interpretation of forecasting performance consequential. When a benchmark continuation has already influenced model training, low error need not measure the ability to predict a new continuation. Recent work identifies overlap, uncertain data partitions, and reused legacy sources as challenges for TSFM evaluation \citep{meyer2025rethinkingeval,li2026tsfmaudit,qiao2026time}. Fresh benchmarks can improve evaluation, but they address a different question from the one faced by a data contributor: \emph{did this model learn from the series that I released?} Answering that question requires evidence about training exposure, rather than a favorable position on a forecasting leaderboard.

\begin{figure}[t]
\centering
\includegraphics[width=\textwidth]{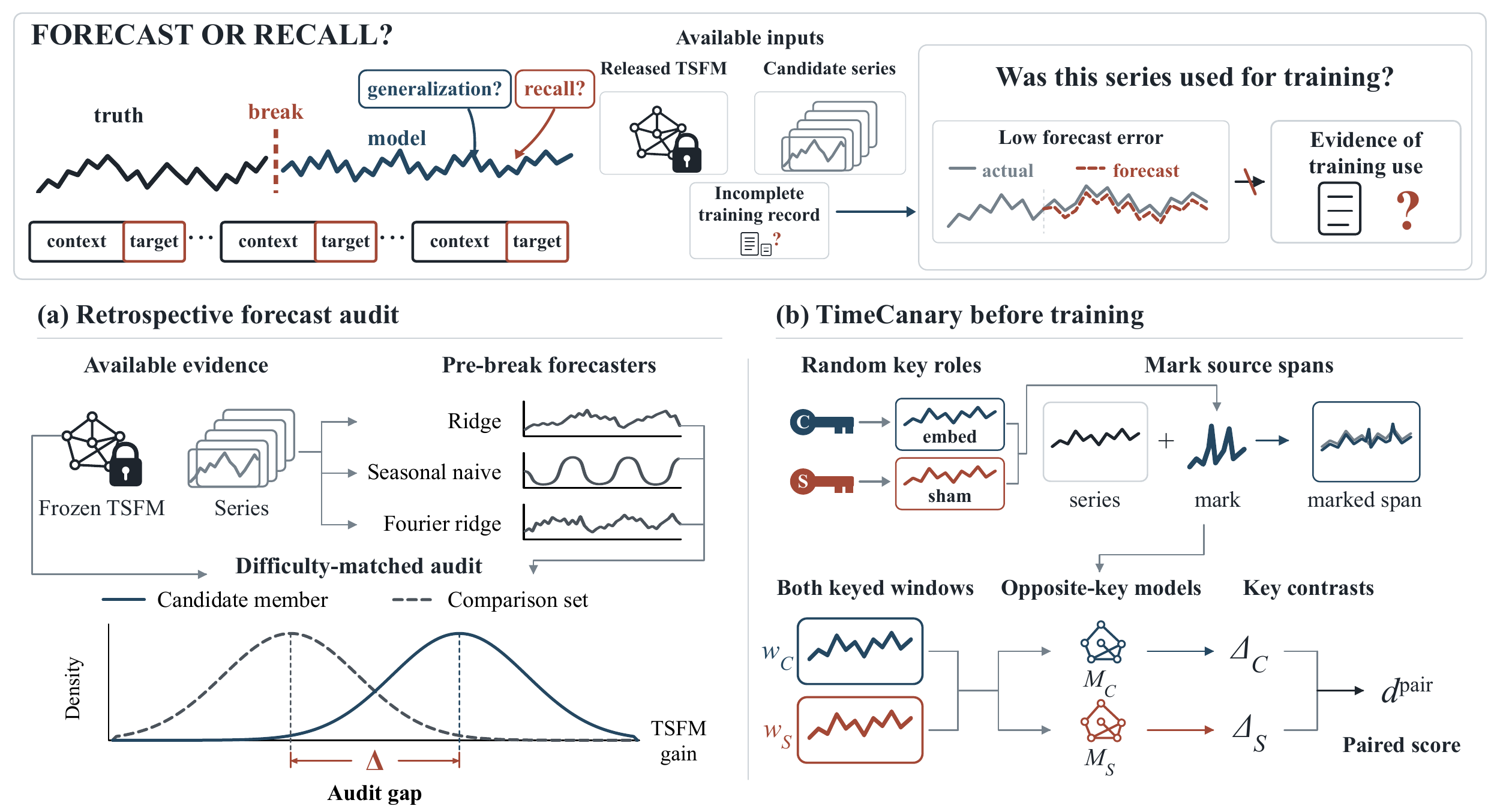}
\caption{From forecasting performance to controlled key attribution. (a) Difficulty-matched candidate and comparison windows yield normalized baseline-minus-TSFM CRPS gains. For each baseline, the audit gap $\Delta$ is the candidate median gain minus the comparison median gain. (b) TimeCanary randomly assigns embedded ($C$) and comparison ($S$) key roles before continued training. Both matched models score both keyed versions of each host, and their opposite-role contrasts form a paired score. Distributions and curves are schematic.}
\label{fig:teaser}
\end{figure}

Behavioral evidence collected after training is difficult to interpret because forecast difficulty and training membership can vary together. Membership and dataset inference can detect differences between candidate records, but differences between data sources can also produce apparent membership signals \citep{maini2024datasetinference,duan2024mia,zhang2025mia}. In our observational audit of a released forecaster, the estimated advantage of a candidate training dataset changes substantially with the forecasting baseline. Requiring agreement across baselines then leaves too few valid comparison pairs for that audit to support a discovery. This motivates designing a controlled comparison before release. It does not imply that every unmarked audit must fail.

The prospective comparison in Figure~\ref{fig:teaser}(b) is simple in principle. Give each source span two candidate secret marks, randomly choose which one to release, and later ask whether the model prefers that mark to the unused alternative on the same underlying span. In time series, implementing this idea requires care. Inputs are continuous, their scales differ, and training crops or patch boundaries need not align with the owner's marks. Moreover, one key may be easier to predict than another even when neither was used in training. A score difference therefore needs a design that separates learned key preference from shared forecasting difficulty.

TimeCanary combines marks embedded before window extraction with randomized key assignments and a paired training comparison. Our established experiments use signatures composed of a few sinusoids, scaled to the source span. A reference model trains under the opposite key assignment. Combining the target and reference contrasts cancels additive key difficulty shared by the two models. We test the resulting preference across physical time blocks, and report diagnostic failures alongside positive findings. The paired experiment requires a matched reference, so it establishes controlled key-specific learning rather than target-only attribution from an arbitrary forecasting interface.

The expanded evidence also changes how the method should be evaluated. Lower owner exposure can weaken attribution, and marked continuation can forgo some of the forecasting gains obtained by unmarked continuation. A systematic search over mark shape, amplitude, and placement identifies a different candidate from the original sinusoidal design. That search informs the next experiment. Its selected cell is not an independent confirmation of the selected design.

Our contributions are threefold.
\begin{itemize}
\item We formulate randomized, key-specific training-data attribution for continuous time series and define the access assumptions needed to interpret the evidence.
\item We develop a paired score that removes shared additive key difficulty, together with cluster-level inference and diagnostic checks that expose misleading score advantages.
\item We characterize attribution across forecasting architectures and host populations, then measure how exposure, reference mismatch, forecasting cost, and mark design constrain its reliability.
\end{itemize}

\section{The Attribution Task}\label{sec:task}
We define the attribution target and the access required to distinguish training exposure from forecasting difficulty.

\subsection{What Is Attributed}
A data owner retains an original series and releases a marked version. A \emph{host} is a selected, nonoverlapping span of one source channel. The owner assigns each host two candidate keys and records which key generated its released mark. After training, the model is scored on the two keyed versions of that same host. Positive attribution evidence is a systematic preference for the assigned training keys across the collection.

The experiments start from released checkpoints and randomize the keys used during continued pretraining. Attribution concerns that intervention. It does not identify every host seen, establish exact recall, or determine membership in the checkpoint's original pretraining.

\subsection{Access and Reference Assumptions}
The owner needs the original host spans, the key assignments, and a way to evaluate the model's forecasting loss on both keyed versions. We study a \emph{single-model score} using the target model and a \emph{paired score} using an additional model trained on the opposite key assignment. The paired models share the checkpoint, training budget, background sampling, and random training schedule. A model trained on unmarked hosts supplies a separate diagnostic.

These requirements exceed access to a point-forecast endpoint. In particular, the paired statistic measures a joint contrast involving two trained models. A reference that has learned a key can contribute signal even if the target has not. The matched training construction is consequently part of the evidence requirement, rather than a reference that can be replaced arbitrarily. We examine failures of that assumption experimentally.

\subsection{What the Observational Audit Establishes}\label{sec:retrospective-fails}
Before introducing marks, we compare a frozen model with forecasters fitted only to observations preceding a regime break. The model's excess forecasting performance is measured relative to difficulty-matched control series. On the audited Moirai checkpoint, the candidate member identified by the published training-data list has a positive estimate across the tested baselines, but the estimate's magnitude is baseline dependent. The conservative audit makes no discoveries after correction because its valid null comparison pool is too small. The estimator, supporting checks, and complete audit are retained in Appendices~\ref{app:estimator-detail} and~\ref{app:audit-detail}.

This is a limitation of that audit on those datasets. Our later unmarked-release experiment randomizes which spans enter continued pretraining and detects exposure without adding a mark (Appendix~\ref{app:extensions}). The purpose of the keyed construction is more specific: it makes the identity of the released mark randomly assigned and permits comparison on the same underlying series.

\section{TimeCanary}\label{sec:proactive-canary}
\begin{figure}[t]
\centering
\includegraphics[width=\textwidth]{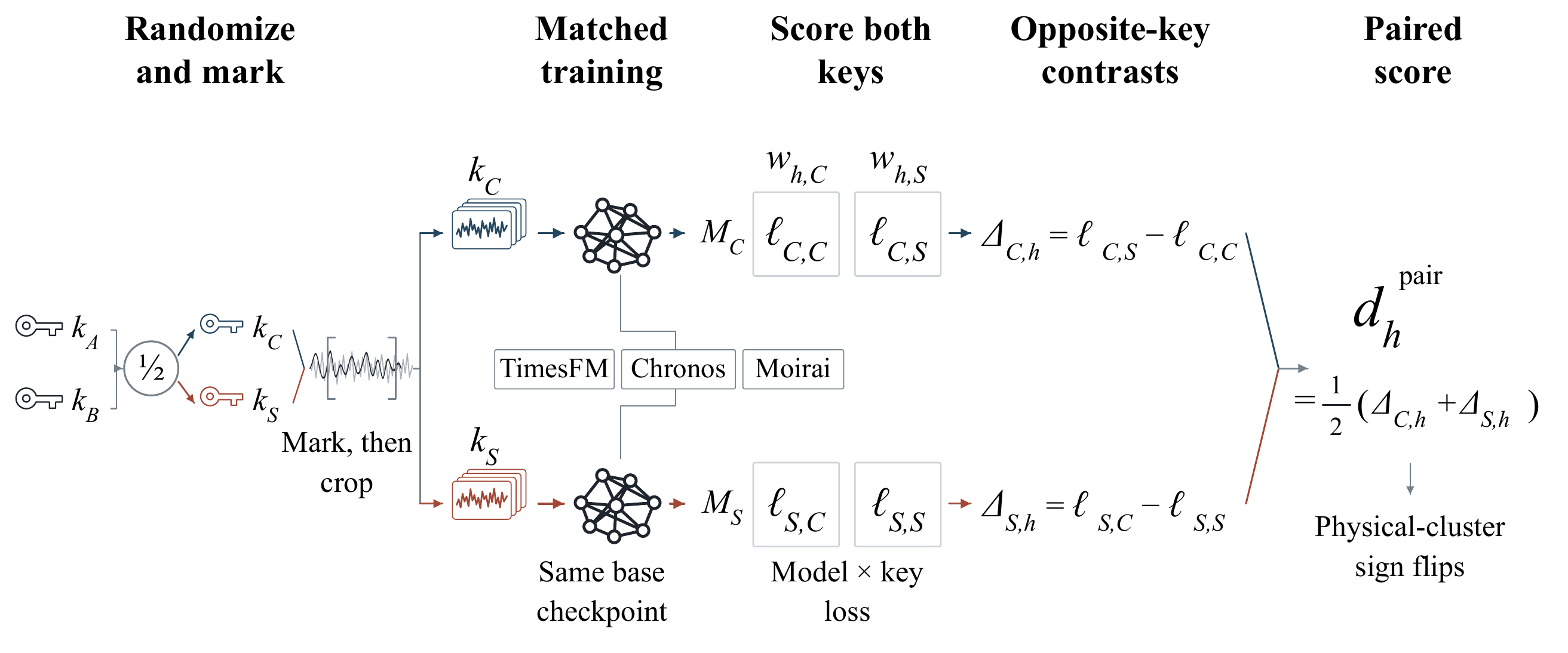}
\caption{TimeCanary's paired-score construction. Random assignment defines the released ($C$) and comparison ($S$) key roles. Signatures are added before windows are cropped. Models from the same checkpoint receive matched training on opposite keys and both score each host's two keyed windows. Matrix losses are indexed by model and key. Averaging the opposite-role contrasts cancels shared additive key difficulty. Inference uses physical time clusters, with diagnostic checks additionally required for attribution.}
\label{fig:protocol}
\end{figure}

TimeCanary compares two randomly assigned marks on the same source span. Figure~\ref{fig:protocol} illustrates the paired-score construction, and Algorithm~\ref{alg:timecanary} gives the full attribution procedure. The following subsections define each component.

\subsection{Attribution Algorithm}
\begin{algorithm}[tb]
\caption{TimeCanary training-data attribution}
\label{alg:timecanary}
\setlength{\fboxsep}{5pt}
\fbox{\begin{minipage}{\dimexpr\linewidth-2\fboxsep-2\fboxrule\relax}
\small
\renewcommand{\algorithmicrequire}{\textbf{Input:}}
\renewcommand{\algorithmicensure}{\textbf{Output:}}
\begin{algorithmic}[1]
\REQUIRE $X=\{x_h\}_{h=1}^N$, $\mathcal H_{1:J}$, $M$, $\alpha$, $R$.
\ENSURE $(G^a,W^a,\widehat p^a,I_W^a,\delta^a)$, $a\in\{\mathrm{single},\mathrm{pair}\}$.
\STATE $(k_{h,0},k_{h,1},k'_{h,0},k'_{h,1})\gets\textsc{FreshKeys}(4)$
\STATE $z_h,z'_h\overset{\mathrm{iid}}{\sim}\operatorname{Bernoulli}(1/2)$
\STATE $(k_{h,C},k_{h,S})\gets(k_{h,z_h},k_{h,1-z_h})$
\STATE $(k'_{h,C},k'_{h,S})\gets(k'_{h,z'_h},k'_{h,1-z'_h})$
\STATE $\widetilde x_{h,k}\gets x_h+\alpha\widehat\sigma_hs_{h,k}$\hfill\textit{mark}
\STATE $w_{h,k}\gets\operatorname{Crop}(\widetilde x_{h,k})$\hfill\textit{same offset}
\FOR{$r=1,\ldots,R$}
  \STATE $M_{q,r}\gets\operatorname{Train}(M,\widetilde X_q,\xi_r)$, $q\in\{C,S\}$
  \STATE $M_{0,r}\gets\operatorname{Train}(M,X,\eta_r)$
  \STATE $(d_{h,r}^{\mathrm{single}},d_{h,r}^{\mathrm{pair}})\gets$ Eqs.~\eqref{eq:deployable}--\eqref{eq:symmetrized-primary}
\ENDFOR
\STATE $\bar d_h^a\gets R^{-1}\sum_r d_{h,r}^a$
\STATE $(G^a,W^a)\gets$ Eq.~\eqref{eq:aggregation}
\STATE $\widehat p^a\gets$ Eq.~\eqref{eq:randomization}
\STATE $I_W^a\gets\operatorname{ClusterBootstrap}_{0.95}(\bar d^a,\mathcal H_{1:J})$
\STATE $\mathcal C^a\gets$ diagnostic checks in \S\ref{sec:canary-prereg-design}
\STATE $\delta^a\gets\operatorname{Decide}(\widehat p^a,W^a,I_W^a,\mathcal C^a)$
\end{algorithmic}
\end{minipage}}
\end{algorithm}
Here $\widetilde X_q=\{\widetilde x_{h,k_{h,q}}\}_h$. Each host receives disjoint fresh key pairs and independent coin flips. Primed keys are never trained. The marked models share $\xi_r$, while $\eta_r$ is independent. The output $\delta^a$ is supported, null, or invalid.

\subsection{Marking Before Window Extraction}\label{sec:canary-method}
For a host $x_h$ of length $L$ and secret key $k$, let $s_{h,k}$ be a reproducible signature standardized over the recorded host interval. The marked host is
\begin{equation}
\widetilde x_{h,k}(t)=x_h(t)+\alpha\widehat\sigma_h s_{h,k}(t),
\label{eq:canary-construction}
\end{equation}
where $\widehat\sigma_h$ is the host standard deviation and $\alpha$ controls relative mark amplitude. The established experiments use
\begin{equation}
u_k(t)=\sum_{j=1}^{q}\sin(2\pi f_jt+\phi_j),\quad
s_{h,k}(t)=\frac{u_k(t)-\bar u_{h,k}}{\widehat\sigma_{u,h,k}}.
\label{eq:fourier}
\end{equation}
The key determines the frequencies and phases. Standardization uses the full marked interval, so reproduction requires its recorded boundaries. The default construction uses three components with frequencies separated from simple near harmonics.

The mark is added to the continuous host before training windows are cropped. Its temporal extent prevents a change of crop alignment from simply skipping a single marked timestamp. Host scaling makes amplitude comparable across measurement units. These choices do not guarantee invariance to preprocessing, which we evaluate separately. The original operating point uses $\alpha=0.12$, 512-step hosts, and 128-step training examples. Appendix~\ref{app:protocol-detail} gives the construction in full. The later design search retains the same randomized comparison while changing signature shape and placement.

Write $C$ for the released key and $S$ for the comparison key assigned in Algorithm~\ref{alg:timecanary}. Both keyed scoring windows use the same underlying observations and scoring offset.

\subsection{Separating Learning From Key Difficulty}\label{sec:canary-symmetrized}
Let $\ell_M(w)$ be the recorded loss of model $M$ on window $w$, with lower values indicating a better fit. For the target $M_C$ trained on the released keys, the single-model contrast is
\begin{equation}
d_h^{\mathrm{single}}=\ell_{M_C}(w_{h,S})-\ell_{M_C}(w_{h,C}).
\label{eq:deployable}
\end{equation}
A positive value favors the assigned training key, but a finite random assignment can still favor intrinsically easier keys.

The paired design trains a second model $M_S$ on the same hosts carrying the opposite keys. For one training seed, define
\begin{equation}
\begin{aligned}
\Delta_{C,h}&=\ell_{M_C}(w_{h,S})-\ell_{M_C}(w_{h,C}),\\
\Delta_{S,h}&=\ell_{M_S}(w_{h,C})-\ell_{M_S}(w_{h,S}),\\
d_h^{\mathrm{pair}}&=\tfrac12(\Delta_{C,h}+\Delta_{S,h}).
\end{aligned}
\label{eq:symmetrized-primary}
\end{equation}
Both terms count preference for the respective model's training key positively. If $e_h(k)$ is an additive key-difficulty term shared by the two models, it contributes $e_h(S)-e_h(C)$ to the first contrast and its negative to the second. It therefore cancels. Model-specific interactions need not cancel on a realized pair. Appendix~\ref{app:nll-decomposition} gives the decomposition and the distinction between this cancellation and the randomization argument.

We report the single-model score alongside the primary paired endpoint to assess the contribution of the opposite-key training role. We use likelihood losses for likelihood-based forecasters and the recorded quantile losses for quantile forecasters. Their scales differ, so raw loss gaps are interpreted within each model family.

\subsection{Inference Over Physical Time Blocks}\label{sec:canary-detection}
Hosts from the same dataset and time block form a physical cluster. Removing hosts near block boundaries prevents retained contexts from overlapping across adjacent blocks. We average repeated seeds within each host because they share the assignment and layout.

For $R$ training seeds, $J$ clusters, and host set $\mathcal H_j$ in cluster $j$, let $N=\sum_j|\mathcal H_j|$ and define
\begin{equation}
\begin{aligned}
\bar d_h&=R^{-1}\sum_{r=1}^{R}d_{h,r},\\
m_j&=|\mathcal H_j|^{-1}\sum_{h\in\mathcal H_j}\bar d_h,\quad
G=J^{-1}\sum_{j=1}^{J}m_j,\\
W&=N^{-1}\sum_{h=1}^{N}\bigl[\ind(\bar d_h>0)+\tfrac12\ind(\bar d_h=0)\bigr].
\end{aligned}
\label{eq:aggregation}
\end{equation}
The gap $G$ weights occupied physical clusters equally. The win rate $W$ weights hosts equally and counts ties as half. Repeated seeds improve the estimate of a host response without increasing the number of randomization units.

Under the sharp null that the recorded key assignments do not affect either fitted scoring function, reversing all host assignments in a cluster negates its $m_j$. Conditional on relative assignments within each cluster, the recorded fair coins thus justify a cluster sign-flip null distribution. The implemented one-sided value uses $B=10{,}000$ sampled sign vectors with an add-one correction \citep{phipson2010permutation}:
\begin{equation}
\widehat p=\frac{1+\sum_{b=1}^{B}\ind(G_b\geq G)}{B+1},\quad
G_b=J^{-1}\sum_j\epsilon_{b,j}m_j.
\label{eq:randomization}
\end{equation}
Here $\epsilon_{b,j}$ are independent fair signs. The assignment argument is exact under the sharp null. The reported value is a Monte Carlo calculation, rather than enumeration of every assignment.

The statistical rule requires $\widehat p<0.01$, $W\geq0.60$, and a 95\% cluster-bootstrap interval for $W$ whose lower endpoint exceeds $0.50$. A small randomization value alone does not meet the rule. The final decision additionally depends on the following checks.

\subsection{Diagnostic Checks and Attribution Decisions}\label{sec:canary-prereg-design}
Key isolation scores a separate pair of keys that neither marked model saw in training. A detected preference invalidates the corresponding attribution score. Base neutrality asks whether the untouched checkpoint already favors the assigned training keys. A failure prevents attribution support in the established settings. Clean-training neutrality applies the single-model contrast to a model trained on unmarked hosts. A failure invalidates that single-model result. The paired design cancels shared additive key difficulty, but this does not establish cancellation of every clean-model interaction.

Mark visibility compares marked and unmarked inputs and is reported as a diagnostic rather than used to veto a learnable mark. The established checks use a failure threshold of $0.10$. Passing them means that these checks found no disqualifying discrepancy, rather than proving the absence of all confounding. Appendix~\ref{app:confirmatory-detail} reports all decisions and control values. The design-selection study later uses its own fixed eligibility rule, which is stated separately.

The decision rule distinguishes a \emph{supported} result from a \emph{null} result that fails the statistical rule or base check, and from an \emph{invalid} result with a failed isolation or clean-training check. These distinctions matter in the experiments because some of the largest preferences do not support attribution.

\section{Attribution Across Models and Data}\label{sec:canary-confirmatory}
We test assigned-key learning across architectures, then vary exposure and reference matching to identify the conditions under which that learning supports attribution.

\subsection{Architecture Transfer and Diagnostic Failures}
The established experiments start from nine checkpoints in six forecasting families and use pooled ETTm1 and weather hosts, with separate ETTm2 and MetroPT-3 studies. Most settings use five training seeds and a common continued-pretraining budget. The follow-up experiments add Chronos-2, TimesFM~2.5, and Toto~2.0. Their losses follow their predictive outputs, with settings and full results in Appendix~\ref{app:extensions}.

\begin{figure}[t]
\centering
\includegraphics[width=\linewidth]{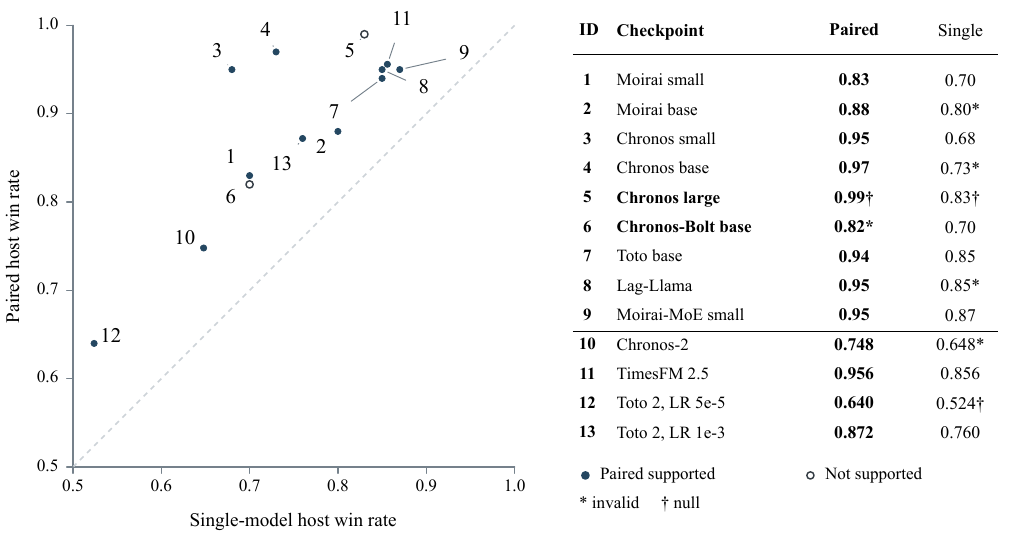}
\caption{Paired versus single-model host win rates on pooled ETTm1 and weather hosts after averaging scores across seeds. The dashed diagonal marks equality. Filled points meet paired attribution criteria, and open points do not. IDs match the key, where $*$ denotes invalid, $\dagger$ null, and LR continuation learning rate.}
\label{fig:win-rates}
\end{figure}

Figure~\ref{fig:win-rates} shows that the paired construction detects key-specific learning across several architectures, while also revealing exceptions to a simple win-rate interpretation. Chronos large strongly favors its assigned key but fails the base-neutrality check. Chronos-Bolt has a positive paired preference but fails key isolation. These cases remain in the comparison because excluding them would hide the role of the decision rule. The separate ETTm2 and MetroPT-3 results show that the signal is not confined to the original pooled host population. They do not establish transfer to every dataset or preprocessing pipeline.

The newer checkpoints further separate score magnitude from supported evidence. The paired test supports attribution in all four added settings. Chronos-2's single-model result fails isolation, while Toto~2.0 at the shared learning rate is inconclusive. Raising Toto's learning rate strengthens both scores on the same host, key, and seed draw (Table~\ref{tab:extensions}). This is evidence of sensitivity to the training recipe, rather than a comparison of intrinsic memorization across model families. Likewise, the different losses and training-window overlap prevent interpreting raw gaps as a cross-family ranking.

\subsection{Mark Coverage and Training Exposure}
A data owner can mark fewer of its own spans, or the trainer can draw fewer batches from the owner's collection. These interventions change different quantities. In the marking-share experiments, reducing coverage leaves the owner-pool sampling schedule fixed. The quarter-marked Chronos setting still supports attribution. The smaller-share and detector-selected subsets require their own checks and are not equivalent random samples of the owner pool (Appendix~\ref{app:marking-share}).

The added exposure experiments instead reduce the owner-pool batch share while marking the eligible owner hosts. Chronos retains paired support at the planned 5\% share, while the exploratory share sweep shows weakening preference as exposure falls. Extending training at a fixed low share strengthens the signal. Moirai small at the tested low share does not meet the full effect criterion despite a small randomization value (Table~\ref{tab:exposure-new}). Thus, the relevant boundary depends on the backbone and training dose. A successful low-coverage result does not by itself establish attribution when owner data are rare in the overall training mix.

\subsection{The Reference Is Part of the Experiment}
Post hoc recombinations of saved runs examine the matching assumption. Single-run comparisons often retain their statistical signal when the reference uses another training seed, although some fail isolation. Permuting the same reference seeds in an average across all seeds leaves the statistic unchanged algebraically. It therefore provides no independent robustness evidence.

Changing training length weakens the paired signal relative to the matched endpoints. More fundamentally, pairing an unmarked target with a marked reference frequently crosses the statistical thresholds (Table~\ref{tab:ref-mismatch-new}). This is not a full diagnostic-aware attribution verdict, but it shows why the paired score cannot establish target exposure under a target-only null. The matched reference must implement the intended counterfactual training role. Background-corpus mismatch remains untested.

\section{Forecasting Cost and Mark Design}\label{sec:design}
A useful mark must balance attribution strength with forecasting cost. We measure that cost on trained models, search for a better operating point, and examine preprocessing and unmarked baselines.

\subsection{Measuring Cost on Unmarked Forecasting Tasks}
The early utility checks apply simple forecasters directly to marked series. They show that host-relative amplitude does not guarantee unchanged forecast error. The model-level follow-up asks a different question: after equal-budget continued pretraining, how do models trained on marked hosts forecast \emph{unmarked}, held-out data relative to models trained on clean hosts?

\begin{figure}[t]
\centering
\includegraphics[width=3.25in]{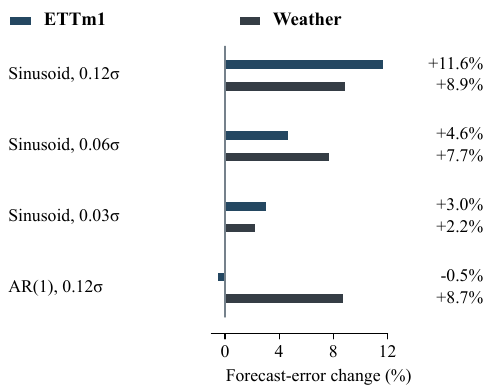}
\caption{Forecasting cost for Chronos-T5-Small after marked versus equal-budget clean continuation, evaluated on held-out unmarked windows. Bars show percentage changes in mean scaled absolute error, with positive values indicating higher error. Amplitudes are relative to host standard deviation $\sigma$, and AR(1) uses $\rho=0.9$. Point estimates are shown, with uncertainty reported in the appendix.}
\label{fig:model-utility}
\end{figure}

Figure~\ref{fig:model-utility} shows that the sinusoidal mark can reduce the forecasting gains obtained from unmarked continuation. This remains a cost even where the marked model improves over the original checkpoint. On ETTm2, which is excluded from continued pretraining in the utility study, the marked models also have higher average error in the reported comparisons. The two reference choices answer different questions and should not be conflated.

Smaller amplitudes retain attribution in some settings while carrying measurable forecast cost. Because separate utility studies use different training draws and evaluation windows, their rows are operating-point measurements rather than a paired dose-response curve. A follow-up autoregressive mark changes the cost profile, but its utility evidence also varies across datasets and uncertainty summaries. The complete intervals and alternative reads are retained in the appendix.

\subsection{Searching Over Shape, Amplitude, and Placement}
The broader search holds the Chronos host layout and training recipe fixed while varying the signature. It crosses eleven mark configurations with three amplitudes and two placement rules, giving a complete 66-cell design-selection study. The configurations include sinusoidal, autoregressive, noise-based, band-limited, spike, and step signatures. The second placement rule leaves sufficiently long flat runs unchanged, addressing a release artifact in which a dense mark breaks exactly repeated values.

The search also reports a base-adjusted single-model score. Let $g_h$ be the target's seed-averaged gap and $b_h$ the untouched checkpoint's gap. The adjusted contrast is
\begin{equation}
a_h=g_h-\widehat\beta b_h,\qquad
\widehat\beta=\operatorname{clip}_{[0,1]}
\frac{\sum_h g_h b_h}{\sum_h b_h^2}.
\label{eq:adjusted}
\end{equation}
The coefficient is zero if the denominator vanishes and is refitted in bootstrap draws. Simultaneously reversing $g_h$ and $b_h$ under a coin swap leaves the coefficient unchanged and negates the adjusted score. Separate unused-key and clean-training checks accompany it. This extension reduces dependence on the realized base-model gap. It does not establish target-only validity in arbitrary deployments or remove the need to assess the training reference assumptions.

\begin{figure}[t]
\centering
\includegraphics[width=\textwidth]{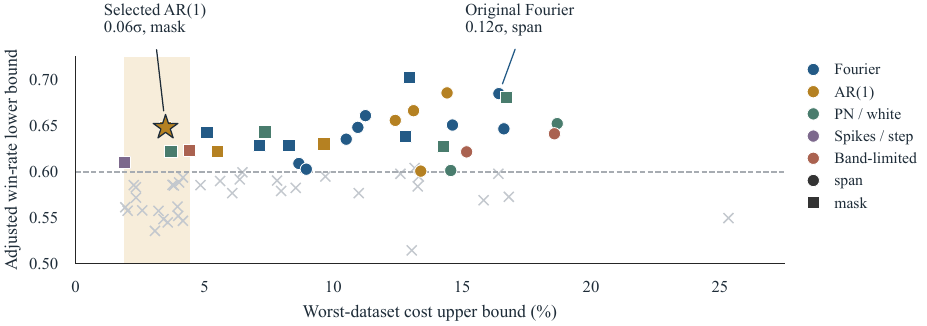}
\caption{Mark-design selection on Chronos-T5-Small. The horizontal axis gives the larger upper bound on the percentage increase in scaled absolute error over clean continuation across ETTm1 and weather. The vertical axis gives the lower bound on adjusted host win rate. Both use 95\% bootstrap intervals. Circles denote full-span marking, squares preservation of long flat runs, and gray crosses ineligible designs. The dashed line marks the win-rate threshold. The star is selected within the shaded cost tolerance. PN denotes pseudonoise and $\sigma$ the host standard deviation.}
\label{fig:selection}
\end{figure}

The fixed rule first requires paired statistical criteria, a stronger lower-bound requirement for the adjusted win rate, and computable cost on common evaluation clusters. Its paired isolation, pooled adjusted isolation, and adjusted clean-training checks use a 0.01 threshold. Base neutrality is reported without gating selection. It then favors low worst-dataset cost, selecting the strongest adjusted lower bound among candidates within a fixed cost tolerance. Figure~\ref{fig:selection} retains every cell, including ineligible settings, so a high raw preference cannot silently substitute for eligibility.

The rule selects an AR(1) signature with correlation $0.9$, amplitude $0.06$, and flat-run masking (Table~\ref{tab:grid-selected}). Its selection cost profile is more favorable than the original reference cell under the rule. This makes it a candidate to confirm, rather than a validated replacement. The search reuses one host layout and jointly examines many choices. Fresh hosts, keys, and seeds, together with a second forecasting family, are needed to establish whether its apparent advantage transfers.

\subsection{Preprocessing and Unmarked Baselines}
The original transformation study separates survival of the waveform from retention of attribution after training. Quantization and moderate noise preserve the single-model support rule in the tested exploratory setting. Stronger noise, window standardization, and downsampling do not. A signal-level matched filter can still detect energy under transformations that defeat model-level attribution. These are different endpoints (Appendix~\ref{app:robustness-detail}).

The original Fourier mark is also detectable by a key-blind classifier on the tested released spans. The newer grid measures additional release artifacts, so no stealth claim follows from the secret key alone. Peak-removal probes measure residual mark energy and do not establish post-removal attribution.

Finally, the randomized no-mark release experiment and its exploratory dataset-inference analysis both detect exposure (Table~\ref{tab:nomark-new}). Their null hypotheses and score constructions differ from assigned-key attribution. They show that marks are not necessary for every controlled exposure test. The available results do not support a general superiority claim over unmarked dataset inference or other attribution rules.

\section{Related Work}\label{sec:related-work}
\paragraph{Foundation forecasting and evaluation.}
Chronos, TimesFM, Moirai, and their successors learn transferable forecasting behavior from heterogeneous corpora \citep{ansari2024chronos,das2024timesfm,woo2024moirai,ansari2025chronos2}. Mixture models and observability-oriented models further broaden the settings in which forecasting representations are reused \citep{shi2024timemoe,liu2025moiraimoe,cohen2025toto}. Audits of overlap and new benchmark construction address the interpretation of zero-shot performance \citep{meyer2025rethinkingeval,li2026tsfmaudit,qiao2026time}. Our question concerns evidence of exposure to a contributor's assigned keys during controlled training, complementing evaluation on fresh data.

\paragraph{Membership and dataset inference.}
Membership inference uses model behavior to distinguish training records \citep{shokri2017membership}. Dataset inference aggregates evidence at collection level \citep{maini2024datasetinference}, while studies of language models document the influence of dataset differences and attack assumptions \citep{duan2024mia,hayes2025limits}. Time-series membership inference studies related privacy risks \citep{johansson2025tsmia}. A membership signal is not automatically a training-data proof, because calibrating the relevant null can require information unavailable to the auditor \citep{zhang2025mia}. Randomizing a prospective key assignment provides an experimental null for a specified intervention.

\paragraph{Canaries, data marks, and provenance.}
Copyright traps and data watermarks create evidence before training by modifying candidate data \citep{meeus2024traps,wei2024watermarks}. Data Taggants studies ownership verification through targeted data changes \citep{bouaziz2025taggants}, and watermark-based contamination detection also uses prospective marking \citep{sander2025watermarking}. TimeWak instead watermarks synthetic time series produced by diffusion models \citep{soi2025timewak}. TimeCanary studies marks added to original forecasting series and the learned preference they induce. Its contribution centers on the randomized within-host comparison, shared-difficulty cancellation in the paired design, and empirical evidence about the conditions under which that comparison remains interpretable.

\section{Discussion and Conclusion}\label{sec:conclusion}
TimeCanary links randomized assignments to learned key preference across diverse forecasters. The studies show why diagnostic checks, matched training roles, and forecasting cost belong in an attribution claim. Fresh-host confirmation of the selected design and evaluation on a second model family are the next steps. Audits of opaque pretraining pipelines additionally require suitable scoring access and reference construction.
\bibliographystyle{abbrvnat}
\bibliography{references}
\appendix
\section{Observational Estimator and Supporting Checks}\label{app:estimator-detail}
\subsection{Definition and Comparison Groups}\label{sec:estimator-validation}
The observational estimator compares forecast performance at regime breaks, where the observed pattern changes.
For a frozen model $M$ and break window $E$, define the excess as the continuous ranked probability
score (CRPS) of a baseline forecaster minus the CRPS of $M$. Positive excess means that the foundation
model beats the baseline. Ridge regression is the default baseline and is fitted only to observations
before the break. Within each comparison arm, CRPS is divided by that arm's median pre-break standard deviation.
For a candidate member set $E_{\mathrm{mem}}$ and a difficulty-matched comparison set $E_{\mathrm{novel}}$, the estimator is
\begin{equation}
\mathrm{inflation}(M)=
\operatorname*{median}_{E\in E_{\mathrm{mem}}}\mathrm{excess}(M,E)
-\operatorname*{median}_{E\in E_{\mathrm{novel}}}\mathrm{excess}(M,E).
\label{eq:observational-inflation}
\end{equation}
The median limits the influence of extreme scores. A candidate effect requires a paired-bootstrap
confidence interval (CI) excluding zero and must clear the within-dataset null threshold. These observational comparisons
use proxy membership labels. They do not identify a causal effect of training exposure.

The within-dataset comparison holds dataset membership fixed and varies the source series. A separate
within-reference comparison holds the reference dataset fixed and is used only in the baseline sensitivity
analysis. The two comparisons address different sources of confounding.

\subsection{Public Benchmark Null Check}\label{app:est-public-null-detail}

The estimator pairs each candidate window with its closest match from a distinct held out dataset. The
matching space contains normalized volatility before the break, break magnitude, and signal to noise
ratio. Aggregation uses the median because excess loss relative to a baseline forecaster is heavy tailed. The within-dataset
control applies the same calculation to series that share the same proxy membership label and uses the largest
absolute inflation as the null threshold.

\begin{table}[!htbp]
\centering
\caption{Public benchmark null check on the OT series of ETTh1 and ETTh2 at horizon 96 and the
recorded matching tolerance. Percentile CIs resample matched window pairs. The final column counts matched windows used for the within-dataset threshold.}
\label{tab:est-public-null}
\begin{tabular}{lccccc}
\toprule
Backbone & Inflation & 95\% CI & Pairs & Null threshold & Null matches \\
\midrule
Chronos-Bolt Base & $+0.0101$ & $[-0.0608, +0.1311]$ & $145$ & $0.3544$ & $14$ \\
TimesFM 2.0 (500M) & $+0.0878$ & $[-0.0534, +0.1569]$ & $146$ & $0.1970$ & $14$ \\
Moirai-1.0-R-large & $-0.0485$ & $[-0.1400, +0.0606]$ & $142$ & $0.3376$ & $14$ \\
Time-MoE (50M) & $-0.0132$ & $[-0.1057, +0.0774]$ & $144$ & $0.3024$ & $116$ \\
\bottomrule
\end{tabular}
\end{table}

All CIs in Table~\ref{tab:est-public-null} include zero, and no estimate clears its within-dataset null threshold.
This is the expected null result for two public benchmarks with no known membership difference.
The check uses proxy labels on one dataset pair, one horizon, and one series, so it does not establish whether
either benchmark was memorized.

\subsection{Matching Tolerance and Heavy-tailed Errors}\label{app:est-tolerance-detail}

The median estimate remains near zero across the tolerances in Table~\ref{tab:est-null-control}.
The widest tolerance leaves very few matched windows for the null threshold.
On the same backbone, the earlier mean-based estimator reported an inflation of $+0.393$ with interval
$[+0.063,+0.822]$. The estimate did not clear its within-dataset null threshold of $0.69$.
Thus an interval excluding zero is insufficient when the estimate does not also clear the backbone's null threshold.

\begin{table}[!htbp]
\centering
\caption{Matching-tolerance sensitivity for Time-MoE on the OT series of ETTh1 and ETTh2 at horizon 96.
Percentile CIs resample matched window pairs. The final column counts matched windows used for the within-dataset threshold.}
\label{tab:est-null-control}
\begin{tabular}{lccccc}
\toprule
Tolerance & Inflation & 95\% CI & Pairs & Null threshold & Null matches \\
\midrule
$1.0$ (loose) & $+0.0191$ & $[-0.0646, +0.1088]$ & $164$ & $0.4184$ & $2$ \\
$0.5$ (recorded) & $-0.0132$ & $[-0.1057, +0.0774]$ & $144$ & $0.3024$ & $116$ \\
$0.3$ (tight) & $+0.0003$ & $[-0.0732, +0.0845]$ & $104$ & $0.3123$ & $91$ \\
\bottomrule
\end{tabular}
\end{table}

\subsection{Known Exposure in Synthetic Series}\label{app:est-constructed-detail}

For a comparison with known exposure, we fine tuned
Moirai-1.1-R-small on 50 synthetic member series and held out 50 independently generated series from
the same distribution. Each series was scored under the base and fine tuned checkpoints. The
per series score was the reduction in NLL after fine tuning, and the constructed-membership gap compared its mean
between members and nonmembers.

\begin{table}[!htbp]
\centering
\caption{Constructed-membership detection under two fine-tuning configurations. CIs bootstrap member
and nonmember synthetic series independently. Several training settings change together, so the comparison does not isolate individual factors.}
\label{tab:est-constructed}
\begin{tabular}{p{0.55\linewidth}ccc}
\toprule
Fine tuning setting & Gap & 95\% CI & AUROC \\
\midrule
Frozen encoder, 3000 steps, learning rate $10^{-4}$, member share $0.5$
  & $+0.302$ & $[+0.110, +0.490]$ & $0.628$ \\
Unfrozen encoder, 8000 steps, learning rate $3{\times}10^{-4}$, member share $0.8$
  & $+6.86$ & $[+6.13, +7.66]$ & $1.000$ \\
\bottomrule
\end{tabular}
\end{table}

The gentler configuration produces a modest but detectable gap. Members still deteriorate relative to
the base checkpoint, but they deteriorate less than nonmembers. The stronger configuration produces
perfect separation because members improve while nonmember performance becomes much worse. The contrast
therefore demonstrates detectability at two joint configurations, but it does not isolate memorization
from forgetting or establish a realistic operating point.

\FloatBarrier
\section{Observational Audit}\label{app:audit-detail}
\subsection{Sensitivity to the Baseline Forecaster}\label{app:audit-anchor-detail}

The audit compares the model with three baseline forecasters: ridge regression, seasonal naive forecasting, and
Fourier ridge regression. Fourier ridge receives the same period information as the seasonal method while
retaining ridge extrapolation. It therefore tests whether the large change between the first two baselines
can be explained by access to periodic structure.

\begin{table}[htbp]
\centering
\caption{Australian electricity demand under the three baselines in the fixed-period audit. Inflation
and its within-dataset null threshold use the same Moirai-1.0-R-large checkpoint and 2194 matched window
pairs. The threshold is the largest absolute inflation among valid comparisons between series in this dataset.}
\label{tab:audit-baseline-member}
\begin{tabular}{lccc}
\toprule
Baseline & Inflation & Null threshold & $p$ \\
\midrule
Ridge & $+0.3366$ & $0.2018$ & $0.333$ \\
Seasonal naive & $+0.0316$ & $0.0169$ & $0.333$ \\
Fourier ridge & $+0.2038$ & $0.0670$ & $0.333$ \\
\bottomrule
\end{tabular}
\end{table}

The seasonal naive estimate is about one tenth of the ridge estimate. This sensitivity concerns the same checkpoint and comparison windows, rather than a change in model identity.

\begin{table}[htbp]
\centering
\caption{Fourier ridge baseline with Moirai-1.0-R-large and ETTh1 as the reference. No dataset clears the
reference null threshold of $0.2418$. Normalized MSE is an independent predictability measure. Source labels follow the published training-data list.}
\label{tab:audit-fourier-confound}
\begin{tabular}{llccc}
\toprule
Dataset & Source label & Normalized MSE & Inflation & Matched pairs \\
\midrule
Australian electricity demand & member & 0.077 & $+0.2038$ & 2194 \\
ETTm1 & nonmember & 0.734 & $-0.0141$ & 604 \\
ETTh2 & nonmember & 1.088 & $-0.0779$ & 166 \\
ETTm2 & nonmember & 1.210 & $+0.0744$ & 689 \\
Exchange rate & nonmember & 3.007 & $+0.0762$ & 68 \\
\bottomrule
\end{tabular}
\end{table}

The candidate member is much easier to forecast than every nonmember in Table~\ref{tab:audit-fourier-confound}.
Across the five datasets, predictability and estimated inflation have Spearman correlation
$\rho=-0.100$. Its exact two-sided permutation value is $p=0.950$. This small comparison does not establish a consistent relation between the two quantities. It also cannot rule out predictability as a confound. The member's
predictability still lies outside the nonmember range. A fitted line at that point would extend beyond the
observed nonmember data, so we do not interpret it.

\subsection{Decision Rule Across Baselines}\label{app:audit-decision-detail}

For each dataset and baseline, let $\Delta$ be the estimated inflation and let $T_0$ be the largest
absolute inflation among valid within-dataset null comparisons. The audit requires the smallest value of
$\Delta-T_0$ across the three baselines to be positive. It also requires a Benjamini and Hochberg
discovery at $q=0.1$ under each baseline. Taking the smallest gap prevents a positive result from
selecting the most favorable baseline.

The reported run uses fixed seasonal periods of 48 for Australian electricity demand, 96 for
ETTm1 and ETTm2, 24 for ETTh1 and ETTh2, and 1 for Exchange rate. Automatically inferred periods also produce zero discoveries. All tables use fixed periods.

\begin{table}[htbp]
\centering
\caption{Audit summary across all baselines. The candidate member is the only dataset with a positive
smallest gap, but no dataset is an FDR discovery because the null pools are too small.}
\label{tab:audit-summary}
\setlength{\tabcolsep}{4pt}
\begin{tabular}{lccccc}
\toprule
Dataset & Smallest gap & Limiting baseline & Pairs & Null pairs & $p$ \\
\midrule
Australian electricity demand & $+0.0148$ & seasonal naive & 2194 & 2 & $0.333$ \\
ETTm1 & $-0.1678$ & ridge & 604 & 3 & $0.750$ \\
ETTm2 & $-0.2305$ & ridge & 689 & 3 & $1.000$ \\
ETTh2 & $-0.1997$ & Fourier ridge & 166 & 3 & $0.750$ \\
Exchange rate & $-0.2634$ & ridge & 68 & 3 & $0.500$ \\
\bottomrule
\end{tabular}
\end{table}

The candidate member from the published training-data list is the only dataset whose point estimate clears every baseline threshold. This
does not become a discovery. With only two valid null comparisons for that dataset, the smallest
possible one-sided empirical value is
\[
  p_{\min}=\frac{1}{2+1}=\frac{1}{3}\approx0.333.
\]
At $q=0.1$ across five datasets, even the most lenient Benjamini and Hochberg critical value is $0.10$.
The available null comparisons therefore cannot produce a small enough probability value, regardless of
the effect size or the number of matched windows. More windows improve the estimate of $\Delta$, but only more
valid series pairs can provide smaller null probability values. This is why the audit has too little power at
any effect size under the planned procedure.

Every observational result above uses Moirai-1.0-R-large \citep{woo2024moirai}, whose LOTSA
pretraining corpus is documented. The candidate and comparison forecasts use the same checkpoint.

The candidate member label for Australian electricity demand is recorded in the published training-data list. The
nonmember labels for the ETT datasets follow explicit exclusion from LOTSA. The Exchange rate label is
weaker because it rests on absence from the published training-data list rather than an explicit exclusion statement.
This uncertainty in the published training-data list is separate from, and additional to, the statistical power limit.

\FloatBarrier
\section{Early Exploratory Experiment}\label{sec:canary-pilot}
This exploratory experiment does not provide attribution evidence.

\subsection{Setup and Planned Result}\label{app:pilot-setup}

The experiment used ETTh1 and Moirai-1.1-R-small. Continued pretraining ran for 800 gradient steps at learning
rate $5\times10^{-5}$ with a frozen encoder. The analysis used 120 nonoverlapping windows, divided equally
between members and controls. At the planned marked share of 0.5, the member windows were divided
equally between marked and unmarked examples.

The planned comparison asked whether marked members benefited more than unmarked members.
Table~\ref{tab:canary-sweep} shows no support for that prediction. The reported 95\% window-bootstrap CI for AUROC
$[0.3733,0.6656]$ includes chance. The canary did not add a detectable membership signal at this operating point.

\subsection{Why the Early Experiment Could Not Establish Attribution}\label{app:pilot-defects}

Four design defects prevent an attribution interpretation.

\begin{enumerate}
  \item \textbf{Key assignment was not randomized.} The trained and unused keys came from fixed,
    separated ranges. The paired test therefore assumed exchangeability that the design did not create.
  \item \textbf{The analysis treated correlated windows as independent.} This problem is called
    pseudoreplication. The counted observations were
    adjacent time windows and channels from one series, not independent physical units. A synthetic check
    with six true clusters showed that treating 30 correlated windows as independent reduced the
    permutation value to its smallest attainable value, while a cluster-level test on the same data returned values
    near $0.02$ to $0.03$.
  \item \textbf{The statistic required two checkpoints.} It compared the base model with its fine tuned
    descendant. A data owner holding only the shipped model could not compute it.
  \item \textbf{The mark was applied after window extraction.} The early design assumed the trainer's context,
    stride, and alignment instead of embedding the mark in the continuous source series.
\end{enumerate}

ETTh1 also supplies only 17 nonoverlapping blocks at the final block length, below the required
minimum of 20 clusters. The available block count is insufficient for the cluster-level test.

\subsection{Exploratory Key Comparisons and Training Duration}\label{app:pilot-patterns}

\begin{table}[htbp]
\centering
\caption{Selected results from the early exploratory experiment. The probability values are not validly calibrated because
the analysis treated correlated windows as independent. The first row is the planned comparison.}
\label{tab:canary-sweep}
\label{tab:canary-seeds}
\begin{tabular}{llccc}
\toprule
Marked share & Comparison and seed & Gap & $p$ & AUROC \\
\midrule
0.50 & Marked versus unmarked members, seed 7 & $+0.0384$ & $0.3362$ & $0.5178$ \\
0.25 & Training key versus unused key, seed 7 & $+0.1447$ & $<10^{-4}$ & $0.6800$ \\
0.50 & Training key versus unused key, seed 7 & $+0.1339$ & $<10^{-4}$ & $0.6056$ \\
0.50 & Training key versus unused key, seed 17 & $+0.1070$ & $<10^{-4}$ & $0.6067$ \\
0.50 & Training key versus unused key, seed 23 & $+0.1535$ & $<10^{-4}$ & $0.6444$ \\
1.00 & Training key versus unused key, seed 7 & $+0.1638$ & $<10^{-4}$ & $0.6475$ \\
\bottomrule
\end{tabular}
\end{table}

The unused key comparison was positive at every checked marked share and at all three repeated training
runs shown in Table~\ref{tab:canary-sweep}. The reported values below $10^{-4}$ do not provide strong
evidence: they match the smallest attainable value expected when correlated windows are treated as independent.
The moderate AUROCs describe the same exploratory pattern but do not fix this validity problem.

A separate step count sweep held the learning rate and window count fixed. Its gaps were $+0.0634$,
$+0.1339$, $+1.0201$, and $+3.1551$ at 400, 800, 3000, and 8000 steps, while AUROC increased from
$0.5567$ to $0.9978$. This steady increase suggested that training was learning something
about the marked windows. It did not show that the learned feature was specific to the assigned key.

The randomized, cluster-level experiment did not show the same frozen-encoder pattern
(Table~\ref{tab:canary-characterization-sweep}). The mark placement, key assignment, and analysis
also differed, so the results are not a direct replication of the early sweep.

\FloatBarrier
\section{Construction and Randomization Inference}\label{app:protocol-detail}
\subsection{Why the Mark Uses a Sparse Fourier Signature}\label{app:fourier-design}

Equation~\eqref{eq:canary-construction} standardizes a sum of sinusoids before scaling it to the host. The original operating point uses three components. Their frequencies are drawn from the fixed band between $0.03$ and $0.45$ cycles per step. A candidate
frequency is accepted only when its ratio to every previously accepted frequency stays more than
$0.02$ away from simple ratios with denominator at most four. This rule avoids near harmonics among the selected components. It does not exclude common seasonal frequencies.

The signature spans the full marked interval, distributing the signal across training crops and patches. Scaling the unit-variance signature by the host standard deviation gives it a comparable relative amplitude across measurement units. The secret key reproduces the frequencies and phases needed to construct both keyed scoring windows from the retained series.

These properties motivate the construction but do not guarantee that the mark survives every data
transformation. Scaling makes mark strength relative to the host rather than dependent on its physical units. It does not ensure that a trained model retains the mark after per-window standardization or resampling. The measured
boundaries appear in Appendix~\ref{app:robustness-detail}.

A matched filter provides a signal level diagnostic. It sums periodogram power at the known frequencies
and divides by local background power. A value near one is expected when the keyed peaks are absent, and
a larger value indicates that spectral energy remains at the keyed frequencies. This diagnostic is not
the attribution statistic, has no role in the membership decision, and is used only for the robustness
study.

\subsection{Continuous Series Marking and Physical Clusters}\label{app:series-marking}

A host is one selected, nonoverlapping span from a source channel, not the whole channel. The
final design uses 512-step spans and 128-step training examples. Each source channel supplies as many
complete spans as fit. A seeded shuffle selects at most 250 hosts before keys are assigned. Thus
250 hosts can come from far fewer than 250 distinct channels. Each experiment fixes its selected
spans before training. The number of occupied clusters $J$ can change when the selected spans fall
in different dataset and time blocks, even when the host count remains 250.

The mark is embedded in a continuous source segment whose length is four times the training example
length. Window extraction occurs afterward. The trainer therefore chooses crop positions, alignment,
and stride without constraints from the marking procedure. 

A cluster contains hosts from one dataset and one block of consecutive time steps. Channels recorded
in that block are grouped, rather than counted as independent series. For example, ETT channels are
measurements from the same physical instrument. Blocks do not overlap, and adjacent blocks are separated
by at least one context length.
Every study must contain at least 20 occupied physical clusters before inference proceeds.

The two candidate keys and each host's embedded key assignment are set before training. Repeated training
runs share the same host layout and assignments. Their host-level
contrasts are averaged before one sign flip test and one cluster bootstrap are computed. Consequently,
the number of training runs does not increase the number of independent units in the test.

The assignments were recorded before training in these controlled experiments. They were not independently time-stamped by an external party. An external ownership audit would additionally need independently verifiable evidence that the assignment was fixed before data release.

\subsection{What the Paired Score Cancels}\label{app:nll-decomposition}

The two candidate keys can differ in difficulty even when neither was observed during
training. The single-model score cannot remove this difference because it scores only one trained
model. The paired-model score introduces the matched model with reversed key roles.

For host $h$, write the score of model $M$ on the window carrying key $k$ as
\begin{equation}
  \ell_{M}(w_k)
  = b_{M,h}+e_h(k)+g_{M,h}(k)-\tau_{M,h}(k),
  \qquad k\in\{C,S\}.
  \label{eq:nll-decomposition}
\end{equation}
The term $b_{M,h}$ is the model and host baseline. The term $e_h(k)$ is the difficulty of fitting
key $k$, shared across models. The term $g_{M,h}(k)$ is a model specific preference that is not
caused by learning this key. The term $\tau_{M,h}(k)$ is the loss reduction associated with learning the
key during training. This equation is a way to divide the score into parts for the argument. It is not an
additional fitted model.

Substituting Eq.~\eqref{eq:nll-decomposition} into the first role gives
\begin{align}
\Delta_{C,h}
 &= \bigl[b_{M_C,h}+e_h(S)+g_{M_C,h}(S)-\tau_{M_C,h}(S)\bigr] \notag\\
 &\quad-\bigl[b_{M_C,h}+e_h(C)+g_{M_C,h}(C)-\tau_{M_C,h}(C)\bigr] \notag\\
 &= e_h(S)-e_h(C)
  +g_{M_C,h}(S)-g_{M_C,h}(C)
  +\tau_{M_C,h}(C)-\tau_{M_C,h}(S).
\label{eq:nll-delta-c}
\end{align}
Because $M_C$ is the shipped model, $\Delta_{C,h}=d_h^{\mathrm{single}}$.
The same substitution for the reversed role gives
\begin{align}
\Delta_{S,h}
 &= \bigl[b_{M_S,h}+e_h(C)+g_{M_S,h}(C)-\tau_{M_S,h}(C)\bigr] \notag\\
 &\quad-\bigl[b_{M_S,h}+e_h(S)+g_{M_S,h}(S)-\tau_{M_S,h}(S)\bigr] \notag\\
 &= e_h(C)-e_h(S)
  +g_{M_S,h}(C)-g_{M_S,h}(S)
  +\tau_{M_S,h}(S)-\tau_{M_S,h}(C).
\label{eq:nll-delta-s}
\end{align}
The baseline cancels inside each contrast. Averaging the two roles then yields
\begin{align}
2d_h^{\mathrm{pair}}
 &= \underbrace{e_h(S)-e_h(C)+e_h(C)-e_h(S)}_{0} \notag\\
 &\quad+\bigl[g_{M_C,h}(S)-g_{M_C,h}(C)
              +g_{M_S,h}(C)-g_{M_S,h}(S)\bigr] \notag\\
 &\quad+\bigl[\tau_{M_C,h}(C)-\tau_{M_C,h}(S)
              +\tau_{M_S,h}(S)-\tau_{M_S,h}(C)\bigr].
\label{eq:nll-cancellation}
\end{align}
Key difficulty therefore cancels exactly, regardless of its size. Other model
preferences need not cancel for one realized pair, but their average contribution is zero under the
randomized key and model role symmetry. The remaining terms compare learning of the assigned training
key with transfer to the other key. This specific key learning contrast is the attribution target.

\subsection{Randomization Distribution and Sampled Probability Values}\label{app:exactness}

The sharp null states that the recorded key assignment has no effect on the fitted models' scores.
Under that null, reversing one host's assignment swaps $w_C$ and $w_S$ while leaving the
scoring functions fixed. The single-model contrast changes sign, and both role contrasts in the
paired-model score change sign, so $d_h^{\mathrm{single}}\mapsto-d_h^{\mathrm{single}}$ and
$d_h^{\mathrm{pair}}\mapsto-d_h^{\mathrm{pair}}$. The randomization
action indexed by $\epsilon_j$ reverses every host assignment in $\mathcal H_j$ at the same time and
therefore sends $m_j$ to $-m_j$. Every fair assignment and its reversed version were equally likely.
The resulting sign-flip distribution is exact under this sharp null, conditional on the relative assignments
inside each cluster. The experiments approximate that distribution with $B=10{,}000$ sampled cluster flips.
For sampled statistics $G^{(1)},\ldots,G^{(B)}$, the reported one-sided probability value is
\begin{equation}
\widehat p_{\mathrm{rand}}=
\frac{1+\sum_{b=1}^{B}\mathbf 1\{G^{(b)}\geq G_{\mathrm{obs}}\}}{B+1}.
\label{eq:sampled-randomization}
\end{equation}
The add-one correction prevents zero probability values \citep{phipson2010permutation}.
The exact null distribution and its Monte Carlo approximation are distinct. Reported values come from the latter.

This change used to form the null distribution differs from swapping the full construction. Swapping both window labels and model
roles leaves $d_h^{\mathrm{pair}}$ unchanged and shows that the score does not depend on which candidate key happened
to receive the embedded role. The randomization test swaps labels only. Keeping these two operations
separate prevents the construction symmetry from being mistaken for the null distribution.

The two marked models use the same random choices. They share weight initialization, batch order, crop
schedule, and background sampling, and differ only in which candidate key appears in the marked spans.
The clean model $M_0$ uses an independent random stream and does not enter the paired score.

\FloatBarrier
\section{Complete Original Attribution Experiments}\label{app:confirmatory-detail}
\subsection{Original Experiment Settings and Support Criteria}\label{app:final-protocol}

The main pooled ETTm1 and weather design selects 250 eligible host spans. The ETTm2 and
MetroPT-3 designs also select 250 hosts, though the selected spans occupy different numbers of
physical clusters (Table~\ref{tab:canary-controls}). Each study uses one checkpoint, one set of host assignments, and five training seeds.
In the final design, each training step drew a whole batch from the owner host pool with a requested
probability of $0.8$, or from background data otherwise. Every tenth step used the owner pool regardless
of the draw, and the achieved rate was recorded.
In these original experiments, the per-window score is NLL for the tested families other than Chronos-Bolt. Chronos-Bolt instead uses
pinball loss on nine forecast quantiles over the 32-step target, averaged over target steps, summed over
quantiles, and divided by the context's instance-normalization scale. Lower scores mean a better fit. Attribution gaps are compared only within a model family.
All experiments in this set except the frozen-encoder study update the model weights for 8000 gradient steps. The learning rate is $5\times10^{-5}$ except for Lag-Llama. A separate learning-rate
check selected $5\times10^{-4}$ for its attribution run. The mark amplitude is $0.12$ times the host standard
deviation except in the $0.06\sigma$ and $0.03\sigma$ experiments.

Support requires a one-sided randomization value below $0.01$, a win rate of at least $0.60$, and a
95\% physical-cluster bootstrap CI whose lower endpoint exceeds $0.50$.
A small randomization value alone does not meet this rule. Over the observed 94 to 104
clusters, the design has approximately $0.83$ power for a true win rate near $0.70$. It has less power
for smaller effects.

Diagnostic checks use a failure threshold of $0.10$. For key isolation, each host gets a second fair-coin
assignment between two keys from ranges disjoint from the training keys. Neither key is used to train
either marked model. The trained models score windows made from the same host span and scoring offset
as the original pair, but with these unused keys. The paired and single-model contrasts are each tested
two-sided. A detected preference invalidates that score. This checks for a key preference that training
on the owner's marked data cannot explain. Base model neutrality instead scores the original key pair
on the untouched checkpoint and yields a null when it
fails. Mark visibility compares marked and unmarked windows and is reported without affecting the final
decision. Clean training neutrality applies the single-model score to a model trained on unmarked data.
It can invalidate the single-model score, but not the paired-model score, because the role swap removes
the same key difficulty. In the table below, \emph{null} means the statistical rule was not met or base model
neutrality failed. \emph{invalid} means key isolation or clean training neutrality failed. Moirai small and Moirai base denote
Moirai-1.1-R-small and Moirai-1.1-R-base.

\begingroup
\small
\setlength{\tabcolsep}{2.8pt}
\renewcommand{\arraystretch}{0.94}
\setlength{\LTpre}{8pt}
\setlength{\LTpost}{0pt}
\setlength{\LTcapwidth}{\linewidth}
\captionsetup{justification=raggedright,singlelinecheck=false}
\begin{longtable}{@{}lcccccc@{}}
\caption{Win rates and attribution decisions by model and setup. $W$ is the host win rate, with 95\% physical-cluster bootstrap CIs.}
\label{tab:canary-confirmatory-studies}\\
\toprule
& \multicolumn{3}{c}{Paired-model} & \multicolumn{3}{c}{Single-model} \\
\cmidrule(lr){2-4}\cmidrule(l){5-7}
Model and setup & $W$ & 95\% CI & Decision & $W$ & 95\% CI & Decision \\
\midrule
\endfirsthead
\multicolumn{7}{@{}l}{\itshape Table~\thetable\ (continued)} \\
\toprule
& \multicolumn{3}{c}{Paired-model} & \multicolumn{3}{c}{Single-model} \\
\cmidrule(lr){2-4}\cmidrule(l){5-7}
Model and setup & $W$ & 95\% CI & Decision & $W$ & 95\% CI & Decision \\
\midrule
\endhead
\endfoot
\multicolumn{7}{@{}l}{\textit{Main model comparisons (pooled ETTm1 and weather)}} \\
Moirai small & $0.83$ & $[0.779,0.876]$ & supported & $0.70$ & $[0.642,0.757]$ & supported \\
Moirai base & $0.88$ & $[0.836,0.915]$ & supported & $0.80$ & $[0.745,0.842]$ & invalid (clean) \\
Chronos small & $0.95$ & $[0.921,0.973]$ & supported & $0.68$ & $[0.628,0.732]$ & supported \\
Chronos base & $0.97$ & $[0.945,0.988]$ & supported & $0.73$ & $[0.677,0.777]$ & invalid (key) \\
Chronos large & $0.99$ & $[0.980,1.000]$ & null (base) & $0.83$ & $[0.787,0.866]$ & null (base) \\
Chronos-Bolt base & $0.82$ & $[0.772,0.863]$ & invalid (key) & $0.70$ & $[0.642,0.746]$ & supported \\
Toto base & $0.94$ & $[0.909,0.966]$ & supported & $0.85$ & $[0.809,0.886]$ & supported \\
Lag-Llama & $0.95$ & $[0.920,0.976]$ & supported & $0.85$ & $[0.800,0.893]$ & invalid (clean) \\
Moirai-MoE small & $0.95$ & $[0.925,0.977]$ & supported & $0.87$ & $[0.827,0.908]$ & supported \\
\addlinespace[2pt]
\multicolumn{7}{@{}l}{\textit{Other host populations}} \\
Chronos small, ETTm2 & $0.95$ & $[0.924,0.979]$ & supported & $0.69$ & $[0.626,0.747]$ & supported \\
Chronos small, MetroPT-3 & $0.95$ & $[0.923,0.976]$ & supported & $0.70$ & $[0.639,0.752]$ & supported \\
Chronos base, ETTm2 & $1.00$ & $[0.987,1.000]$ & supported & $0.78$ & $[0.727,0.827]$ & supported \\
Chronos base, MetroPT-3 & $0.98$ & $[0.967,0.996]$ & supported & $0.77$ & $[0.719,0.821]$ & supported \\
Toto base, MetroPT-3 & $0.93$ & $[0.895,0.957]$ & supported & $0.85$ & $[0.807,0.895]$ & supported \\
\addlinespace[2pt]
\multicolumn{7}{@{}l}{\textit{Additional design checks (pooled ETTm1 and weather)}} \\
Frozen Moirai small & n/a & n/a & not defined & $0.52$ & $[0.457,0.577]$ & null \\
Unfrozen Moirai small & n/a & n/a & not defined & $0.76$ & $[0.702,0.809]$ & invalid (clean) \\
Chronos small, 25\% marked & $0.92$ & $[0.850,0.982]$ & supported & $0.68$ & $[0.569,0.790]$ & supported \\
Chronos small, detector survivors & $0.98$ & $[0.944,1.000]$ & supported & $0.70$ & $[0.600,0.800]$ & supported \\
Chronos small, $0.06\sigma$ & $0.92$ & $[0.891,0.956]$ & supported & $0.61$ & $[0.539,0.673]$ & supported \\
Chronos small, $0.03\sigma$ & $0.87$ & $[0.827,0.909]$ & invalid (key) & $0.62$ & $[0.554,0.682]$ & invalid (key) \\
\bottomrule
\end{longtable}

\noindent\makebox[\linewidth][c]{\parbox{0.85\linewidth}{\small\textit{Note.} Parentheses name failed checks. All defined paired scores and all single-model scores other than frozen Moirai small had one-sided randomization values below $0.001$. The frozen result had $p=0.286$.}}
\endgroup

\begingroup
\small
\setlength{\tabcolsep}{3.4pt}
\renewcommand{\arraystretch}{0.94}
\captionsetup{justification=raggedright,singlelinecheck=false}
\begin{table}[!htbp]
\caption{Attribution gaps and diagnostic checks by model and setup.}
\label{tab:canary-controls}
\centering
\begin{tabular}{@{}lrrr@{}}
\toprule
\multicolumn{4}{@{}l}{\textbf{Attribution gaps}} \\
Model and setup & $J$ & Paired $G$ & Single $G$ \\
\midrule
\multicolumn{4}{@{}l}{\textit{Main model comparisons (pooled ETTm1 and weather)}} \\
Moirai small & 102 & $+0.2135$ & $+0.1997$ \\
Moirai base & 95 & $+0.2622$ & $+0.3157$ \\
Chronos small & 97 & $+0.1129$ & $+0.1249$ \\
Chronos base & 99 & $+0.2032$ & $+0.1950$ \\
Chronos large & 99 & $+0.2308$ & $+0.2547$ \\
Chronos-Bolt base & 98 & $+1.4751$ & $+1.2423$ \\
Toto base & 93 & $+0.3858$ & $+0.3794$ \\
Lag-Llama & 101 & $+8.7306$ & $+8.4096$ \\
Moirai-MoE small & 98 & $+0.2929$ & $+0.2867$ \\
\addlinespace[2pt]
\multicolumn{4}{@{}l}{\textit{Other host populations}} \\
Chronos small, ETTm2 & 67 & $+0.1703$ & $+0.1745$ \\
Chronos small, MetroPT-3 & 223 & $+0.1818$ & $+0.1920$ \\
Chronos base, ETTm2 & 68 & $+0.2280$ & $+0.2274$ \\
Chronos base, MetroPT-3 & 229 & $+0.2645$ & $+0.2751$ \\
Toto base, MetroPT-3 & 232 & $+0.3678$ & $+0.3632$ \\
\addlinespace[2pt]
\multicolumn{4}{@{}l}{\textit{Additional design checks (pooled ETTm1 and weather)}} \\
Frozen Moirai small & 94 & n/a & $+0.0137$ \\
Unfrozen Moirai small & 104 & n/a & $+0.2484$ \\
Chronos small, 25\% share & 50 & $+0.2101$ & $+0.1989$ \\
Chronos small, survivors & 66 & $+0.1969$ & $+0.1917$ \\
Chronos small, $0.06\sigma$ & 99 & $+0.0812$ & $+0.0676$ \\
Chronos small, $0.03\sigma$ & 93 & $+0.0639$ & $+0.0677$ \\
\bottomrule
\end{tabular}

\end{table}

\begin{table}[!htbp]
\ContinuedFloat
\caption[]{Attribution gaps and diagnostic checks by model and setup (continued).}
\centering
\begin{tabular}{@{}lrrrr@{}}
\toprule
\multicolumn{5}{@{}l}{\textbf{Diagnostic check values}} \\
Model and setup & \shortstack{Paired\\key} & \shortstack{Single\\key} &
\shortstack{Base\\neutrality} & \shortstack{Clean\\neutrality} \\
\midrule
\multicolumn{5}{@{}l}{\textit{Main model comparisons (pooled ETTm1 and weather)}} \\
Moirai small & 0.135 & 0.217 & 0.622 & 0.996 \\
Moirai base & 0.860 & 0.515 & 0.797 & $\mathbf{0.048}$ \\
Chronos small & 0.363 & 0.423 & 0.147 & 0.695 \\
Chronos base & 0.103 & $\mathbf{0.024}$ & 0.180 & 0.573 \\
Chronos large & 0.729 & 0.760 & $\mathbf{0.062}$ & 0.115 \\
Chronos-Bolt base & $\mathbf{0.057}$ & 0.135 & 0.506 & 0.615 \\
Toto base & 0.954 & 0.909 & 0.455 & 0.858 \\
Lag-Llama & 0.427 & 0.976 & 0.634 & $\mathbf{0.085}$ \\
Moirai-MoE small & 0.211 & 0.111 & 0.565 & 0.277 \\
\addlinespace[2pt]
\multicolumn{5}{@{}l}{\textit{Other host populations}} \\
Chronos small, ETTm2 & 0.703 & 0.683 & 0.307 & 0.312 \\
Chronos small, MetroPT-3 & 0.925 & 0.982 & 0.337 & 0.720 \\
Chronos base, ETTm2 & 0.466 & 0.564 & 0.445 & 0.680 \\
Chronos base, MetroPT-3 & 0.678 & 0.547 & 0.493 & 0.690 \\
Toto base, MetroPT-3 & 0.984 & 0.299 & 0.502 & 0.582 \\
\addlinespace[2pt]
\multicolumn{5}{@{}l}{\textit{Additional design checks (pooled ETTm1 and weather)}} \\
Frozen Moirai small & n/a & 0.949 & 0.205 & 0.223 \\
Unfrozen Moirai small & n/a & 0.519 & 0.367 & $\mathbf{0.057}$ \\
Chronos small, 25\% share & 0.549 & 0.624 & 0.779 & 0.144 \\
Chronos small, survivors & 0.188 & 0.204 & 0.145 & 0.385 \\
Chronos small, $0.06\sigma$ & 0.364 & 0.413 & 0.970 & 0.147 \\
Chronos small, $0.03\sigma$ & $\mathbf{0.046}$ & $\mathbf{0.078}$ & 0.146 & 0.465 \\
\bottomrule
\end{tabular}
\end{table}
\endgroup

Both panels of Table~\ref{tab:canary-controls} use the same rows as Table~\ref{tab:canary-confirmatory-studies}. The symbol $J$ counts physical clusters.
Diagnostic values are probability values. Bold values failed the $0.10$ check. Paired key and single
key are the two key isolation checks. N/a means the score was not defined. The quarter marked and
detector survivor experiments reused the full share clean model. Attribution gap units differ for
Lag-Llama, Moirai-MoE, and Chronos-Bolt, so gaps are compared only within a model family.

The mark visibility check met its reporting threshold in every experiment and did not affect the
decision after the initial frozen experiment. The signed Chronos-Bolt value was negative because eight
unmarked windows had flat contexts at the instance normalizer's minimum scale.

The paired score requires both key isolation and base-model neutrality. At a nominal failure
threshold of $0.10$ per check, their combined probability of denying support to a valid result is
about $19\%$ if the checks are independent. The single-model rule also requires clean-training neutrality,
raising this nominal probability to about $27\%$ under the same assumption. These calculations describe
the cost of the diagnostic gates, rather than their sensitivity to every possible confound. Only key
isolation is classified as an invalidating check for the paired score. A base-model failure is recorded
as no support.

The frozen-encoder experiment is excluded from this calculation because it used a different visibility criterion. Of the nineteen experiments governed by clean-training neutrality, seventeen trained fresh clean models. The quarter marked and
detector survivor experiments reused the full share clean model. Three of the seventeen fresh models
failed the check. Under a binomial failure probability of
$0.10$, the probability of at least three failures in seventeen is approximately $0.238$. The observed count is
therefore not unusual under the stated check behavior.

\subsection{Encoder Updates, Amplitude, and Training Duration}\label{app:characterization}

Table~\ref{tab:canary-characterization-sweep} varies training duration at amplitude $0.12\sigma$ and amplitude at 3000 steps. The shared $0.12\sigma$, 3000-step setting appears once for each encoder configuration. These comparisons are exploratory. All but the frozen-encoder 3000-step result use one training seed. A dagger marks nine cells completed after setting selection and excluded from that choice.

With the encoder fixed, the reported intervals cover chance throughout the tested grid.
Updating the encoder produces a larger response with longer training. At 3000 steps, increasing
amplitude beyond $0.12\sigma$ produces little further gain. The attribution experiments use the
trainable-encoder, 8000-step setting. The amplitude checks at 8000 steps evaluate a different part of
the design space from the 3000-step amplitude sweep.

\begin{table}[htbp]
\centering
\caption{Encoder, amplitude, and training-duration checks. CIs for host win rate $W$ use a 95\% physical-cluster bootstrap. The frozen $0.12\sigma$, 3000-step row repeats the five-seed initial experiment in Tables~\ref{tab:canary-confirmatory-studies} and~\ref{tab:canary-controls}. Other rows are single-run checks.}
\label{tab:canary-characterization-sweep}
\begin{tabular}{llcccc}
\toprule
Encoder & Amplitude & Steps & $G$ & $p_{\mathrm{rand}}$ & $W$ [95\% CI] \\
\midrule
frozen$^\dagger$ & $0.12\sigma$ & 400 & $+0.0228$ & 0.184 & 0.524 [0.468, 0.585] \\
frozen$^\dagger$ & $0.12\sigma$ & 800 & $+0.0261$ & 0.147 & 0.488 [0.427, 0.556] \\
frozen & $0.12\sigma$ & 3000 & $+0.0137$ & 0.286 & 0.516 [0.457, 0.577] \\
frozen & $0.12\sigma$ & 8000 & $+0.0067$ & 0.403 & 0.528 [0.460, 0.597] \\
frozen$^\dagger$ & $0.03\sigma$ & 3000 & $+0.0004$ & 0.491 & 0.492 [0.428, 0.558] \\
frozen$^\dagger$ & $0.06\sigma$ & 3000 & $+0.0054$ & 0.397 & 0.512 [0.446, 0.584] \\
frozen & $0.25\sigma$ & 3000 & $+0.0089$ & 0.338 & 0.496 [0.431, 0.562] \\
frozen & $0.50\sigma$ & 3000 & $+0.0117$ & 0.283 & 0.516 [0.452, 0.585] \\
unfrozen$^\dagger$ & $0.12\sigma$ & 400 & $+0.0444$ & 0.070 & 0.564 [0.504, 0.626] \\
unfrozen$^\dagger$ & $0.12\sigma$ & 800 & $+0.0336$ & 0.141 & 0.532 [0.474, 0.596] \\
unfrozen & $0.12\sigma$ & 3000 & $+0.1021$ & 0.0003 & 0.580 [0.527, 0.638] \\
unfrozen & $0.12\sigma$ & 8000 & $+0.2210$ & $<10^{-4}$ & 0.672 [0.613, 0.728] \\
unfrozen$^\dagger$ & $0.03\sigma$ & 3000 & $+0.0240$ & 0.078 & 0.532 [0.467, 0.598] \\
unfrozen$^\dagger$ & $0.06\sigma$ & 3000 & $+0.0457$ & 0.013 & 0.552 [0.495, 0.607] \\
unfrozen & $0.25\sigma$ & 3000 & $+0.0988$ & $<10^{-4}$ & 0.588 [0.524, 0.650] \\
unfrozen$^\dagger$ & $0.50\sigma$ & 3000 & $+0.0830$ & 0.001 & 0.560 [0.496, 0.628] \\
\bottomrule
\end{tabular}
\end{table}

\subsection{Diagnostic Failures and Model-specific Settings}\label{app:study-progression}

The frozen-encoder experiment returned a null and had a positive mark-visibility diagnostic.
Its exclusion rule treated visibility as a failure, although a learnable mark can be visible to the
base model. Visibility is descriptive in the remaining experiments. The unfrozen single-model
experiment failed clean-training neutrality. The paired-model experiments retain the single-model
score as a secondary result with separate checks. The first two paired experiments used new hosts,
keys, and training seeds independent of those used for setting selection.

The clean training neutrality check also failed for the single-model result in the paired Moirai base experiment.
In that experiment and the unfrozen single-model Moirai experiment, the clean model gap
had the same sign across the two key ranges and was concentrated in weather. This pattern is consistent with an
unlucky realized key difference rather than a systematic asymmetry between the key ranges. The finding
does not make either single-model result valid. It illustrates why the matched role swap is needed.

An additional Chronos run used synthetic background data rather than the intended background corpus.
It is excluded from the main experiment counts. Its paired win rate was $0.952$
(95\% CI $[0.925,0.975]$). This exploratory result does not replace the reported run with the intended background.

The Toto study required 128 input samples instead of 96 and used a 192 sample scoring window. Its host
layout, cluster definition, and score definition remained unchanged. Toto training crops overlapped scoring
windows more strongly than the Chronos crops, with mean overlap of 58.2\% rather than 33.2\%.
Consequently, its raw gap and single-model win rate are not evidence of a stronger mechanism across model
families. Raw loss gaps are not compared across families. Neither the scoring inputs nor any possible training crops reached the checkpoint's scale limit.

\subsection{Marking a Subset of the Owner Collection}\label{app:marking-share}

The 25\% experiment marked 62 hosts in 50 physical clusters and supported both scores
(Table~\ref{tab:canary-confirmatory-studies}). Every applicable diagnostic check passed.
The additional 50\% study is characterization without a confirmatory verdict. Its paired-model win rate was
0.960 (95\% CI $[0.923,0.991]$).

At 10\%, the paired-model win rate was 0.920 (95\% CI $[0.800,1.000]$), but key isolation failed at
$p=0.068$, so this point cannot support attribution.

The paired-model gap increases as the marked share falls. Recomputing the full share result on the same
hosts accounts for only about 16\% to 24\% of that increase. The remaining difference is
not explained by this host comparison. The data therefore support attribution at one quarter marking, but they do not support a
claim that lower marking shares strengthen the mechanism.

\FloatBarrier
\section{Transformations, Forecast Cost, and Removal}\label{app:robustness-detail}
\subsection{Forecast Cost and Attribution after Transformations}\label{app:utility-robustness}

The selected amplitude has a measurable forecasting cost for simple forecasters
(Table~\ref{tab:legacy-forecast-cost}). Most reported intervals indicate increased error. The ridge
result on ETTm1 is the exception. At larger tested amplitudes, every dataset and forecaster combination
showed increased error. These checks evaluate forecasting directly on modified data.

\begin{table}[htbp]
\centering
\caption{Input-level forecasting cost at amplitude $0.12\sigma$, reported as percentage changes in MAE relative to unmarked inputs. Positive values indicate higher error. The 95\% percentile CIs resample source series.}
\label{tab:legacy-forecast-cost}
\begin{tabular}{llcc}
\toprule
Dataset & Forecaster & MAE change (\%) & 95\% CI \\
\midrule
ETTm1 & Ridge & $+0.2$ & $[-0.3,1.0]$ \\
ETTm1 & Seasonal naive & $+3.3$ & $[0.4,7.2]$ \\
Weather & Ridge & $+9.2$ & $[2.9,16.7]$ \\
Weather & Seasonal naive & $+0.5$ & $[0.2,0.8]$ \\
\bottomrule
\end{tabular}
\end{table}

\begin{figure}[htbp]
\centering
\includegraphics[width=0.92\linewidth]{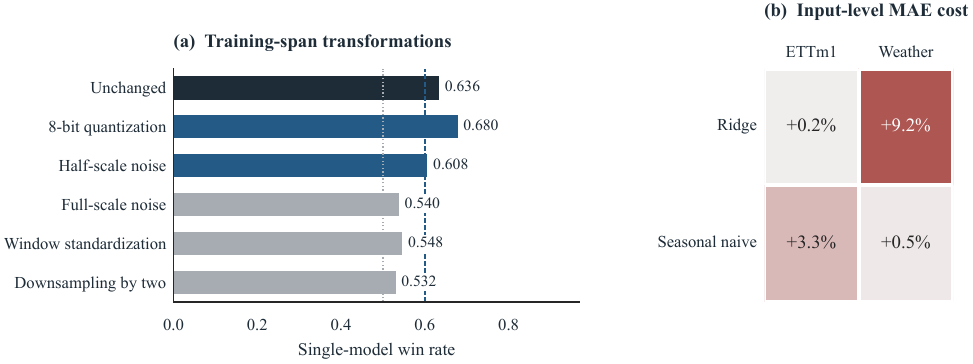}
\caption{Training-data transformations and input-level forecasting cost. (a) Single-model host win rates for Moirai small, evaluated on unchanged keyed windows after training on transformed marked spans. Blue transformation bars retain attribution support and gray bars do not. Dotted and dashed guides mark chance and the win-rate criterion. (b) Percentage changes in mean absolute error for simple forecasters evaluated directly on marked inputs at amplitude $0.12\sigma$, where $\sigma$ is the host standard deviation.}
\label{fig:robustness}
\end{figure}

The exploratory training-data transformation study used one training run and 102 clusters with Moirai small. Each
model trained on transformed marked spans and was scored on the owner's unchanged keyed windows.
Figure~\ref{fig:robustness}(a) reports the win rates. Eight-bit quantization and noise at half the mark's
standard deviation retained support, with 95\% CIs $[0.632,0.727]$ and $[0.545,0.668]$, respectively. Full scale
noise, per window standardization, and downsampling by two failed the full support rule. Downsampling
changes the keyed frequency grid and shows a tested limit after transformation.

\subsection{Detection and Removal Without the Key}\label{app:blind-adversary}

Unlike the mark visibility check in \S\ref{sec:canary-prereg-design}, this study asks whether a party
without the key can find the mark. It used the 250 marked spans from the full share Chronos experiment in 97 physical
clusters. The simulated outside party knew the scheme and had the released spans, but not the key or
the owner's clean series. It trained two classifiers on marked and unmarked simulations from ETTm2,
ETTh1, ETTh2, and Exchange rate, all outside the owner's pool. Two direct peak statistics required no
training.

The two peak statistics have no classification threshold, so TPR and FPR do not apply. The last two
rows of Table~\ref{tab:blind} repeat the probe on the same population at smaller amplitudes and report
the detector selected using simulated validation data.

\begin{table}[htbp]
\centering
\caption{Detection of the full-share Chronos mark without the key. Bracketed values are 95\% percentile CIs from a physical-cluster bootstrap. Classifier thresholds keep the false positive rate at or below 5\%.}
\label{tab:blind}
\setlength{\tabcolsep}{3pt}
\begin{tabular}{lccccc}
\toprule
Detector & \shortstack{AUROC\\{[95\% CI]}} & \shortstack{ETTm1\\AUROC} & \shortstack{Weather\\AUROC} & \shortstack{TPR\\{[95\% CI]}} & \shortstack{FPR\\{[95\% CI]}} \\
\midrule
Three spectral peaks & \begin{tabular}[t]{@{}c@{}}0.910\\$[0.882, 0.936]$\end{tabular} & 0.838 & 0.924 & n/a & n/a \\
Referenced peak score & \begin{tabular}[t]{@{}c@{}}0.865\\$[0.832, 0.894]$\end{tabular} & 0.772 & 0.913 & n/a & n/a \\
Logistic regression & \begin{tabular}[t]{@{}c@{}}0.944\\$[0.921, 0.964]$\end{tabular} & 0.852 & 0.970 & \begin{tabular}[t]{@{}c@{}}0.608\\$[0.541, 0.665]$\end{tabular} & \begin{tabular}[t]{@{}c@{}}0.004\\$[0.000, 0.012]$\end{tabular} \\
Boosted trees & \begin{tabular}[t]{@{}c@{}}0.949\\$[0.928, 0.967]$\end{tabular} & 0.848 & 0.979 & \begin{tabular}[t]{@{}c@{}}0.648\\$[0.580, 0.705]$\end{tabular} & \begin{tabular}[t]{@{}c@{}}0.024\\$[0.008, 0.044]$\end{tabular} \\
\midrule
Boosted trees at $0.06\sigma$ & \begin{tabular}[t]{@{}c@{}}0.889\\$[0.857, 0.916]$\end{tabular} & 0.675 & 0.951 & \begin{tabular}[t]{@{}c@{}}0.428\\$[0.359, 0.496]$\end{tabular} & \begin{tabular}[t]{@{}c@{}}0.008\\$[0.000, 0.020]$\end{tabular} \\
Logistic regression at $0.03\sigma$ & \begin{tabular}[t]{@{}c@{}}0.776\\$[0.735, 0.813]$\end{tabular} & 0.555 & 0.848 & \begin{tabular}[t]{@{}c@{}}0.308\\$[0.240, 0.379]$\end{tabular} & \begin{tabular}[t]{@{}c@{}}0.008\\$[0.000, 0.020]$\end{tabular} \\
\bottomrule
\end{tabular}
\end{table}

The boosted tree detector screened the released spans at the operating point in Table~\ref{tab:blind}.
Dropping the spans classified as marked left 88 spans in 66 physical clusters.
Because this subset was selected, the 25\% result does not apply.
A separate experiment trained on these surviving marked spans, with clean spans replacing those dropped.
Its single-model score was supported. Its paired score was also supported, but its matched model trained
on sham marks that the detector had not screened, so that score is an upper bound for this removal setting
(Table~\ref{tab:canary-confirmatory-studies}).

Three removal procedures were applied to every marked span. A three peak notch retained a median 61.7\%
of the mark's RMS amplitude. Least squares subtraction at three or five peaks retained 52.5\% and 56.6\%.
The best procedure reduced the mark to at most one quarter on 44\% of hosts while adding $0.044\sigma$
distortion to an unmarked span. These peak-removal tests show reduction, not attribution after removal.

\subsection{Signal Survival after Data Transformations}\label{app:signal-survival}

The matched filter was evaluated before and after seven data transformations on real ETTm1 and weather windows,
with a separate simulated null for each setting. This tests one window, not trained model attribution.

\begin{table}[htbp]
\centering
\caption{Signal survival after data transformations. Each row uses 1000 marked and 1000 null trials
(Monte Carlo standard error about 1.6 percentage points). Source lengths and simulated null thresholds
vary, so detection power is not directly comparable across rows.}
\label{tab:mark-survival}
\begin{tabular}{lccc}
\toprule
Transformation & Source samples & Mean score & Detection power \\
\midrule
No transformation & 128 & 3.131 & 0.636 \\
Downsampling by two & 256 & 3.393 & 0.695 \\
Downsampling by four & 512 & 2.758 & 0.437 \\
Moving average over three samples & 128 & 3.043 & 0.527 \\
Moving average over seven samples & 128 & 2.877 & 0.506 \\
Noise at half the mark scale & 128 & 2.937 & 0.572 \\
Noise at the full mark scale & 128 & 2.689 & 0.603 \\
Off grid resampling by 2.37 & 302 & 2.597 & 0.409 \\
\bottomrule
\end{tabular}
\end{table}

Smoothing and off grid resampling had lower mean scores and detection power than the unchanged setting
in this probe.

The signal level test asks whether spectral energy remains in one transformed window. The model level
test asks whether a model trained after resampling still prefers the original keyed window. Signal survival
is needed for attribution after a transformation, but it is not enough.

\section{Additional Experiments and Design Selection}\label{app:extensions}

\subsection{Newer Checkpoints Test Different Forecasting Outputs}\label{app:new-checkpoints}

The newer-checkpoint experiments retain the randomized key assignment and matched training roles.
Each uses 250 hosts pooled from ETTm1 and weather and a three-component mark at $0.12\sigma$.
Forecasting losses follow each model's output representation.
Chronos-2 uses pinball loss in arcsinh-standardized units.
TimesFM 2.5 uses pinball loss in the model's globally normalized units.
Toto 2.0 uses pinball loss in its asinh-scaled space.
These loss scales differ, so the magnitudes of the gaps are not comparable across model families.

\begin{table}[htbp]
\centering\small
\caption{Newer-checkpoint results under controlled continued pretraining. $G$ is the positive-training-key loss contrast and $W$ is host win rate. CIs resample physical clusters after averaging five training seeds. Decisions apply each score's diagnostic checks. The two Toto rows share hosts, keys, and seeds.}
\label{tab:extensions}
\setlength{\tabcolsep}{2pt}
\begin{tabular}{lccrcrcl}
\toprule
Checkpoint & Rate & Clusters & $G_{\rm pair}$ & \shortstack{$W_{\rm pair}$\\{[95\% CI]}} & $G_{\rm single}$ & \shortstack{$W_{\rm single}$\\{[95\% CI]}} & Decisions \\
\midrule

Chronos-2 & $5\!\times\!10^{-5}$ & 95 & $+0.8245$ & 0.748 [0.687, 0.804] & $+0.8734$ & 0.648 [0.590, 0.703] & Supported / check failed \\

TimesFM 2.5 & $5\!\times\!10^{-5}$ & 99 & $+1.0144$ & 0.956 [0.932, 0.978] & $+1.0272$ & 0.856 [0.811, 0.898] & Supported / supported \\

Toto 2.0 & $5\!\times\!10^{-5}$ & 92 & $+0.0041$ & 0.640 [0.578, 0.703] & $+0.0042$ & 0.524 [0.464, 0.585] & Supported / inconclusive \\

Toto 2.0 & $10^{-3}$ & 92 & $+0.0444$ & 0.872 [0.828, 0.913] & $+0.0447$ & 0.760 [0.706, 0.813] & Supported / supported \\

\bottomrule
\end{tabular}
\end{table}

The paired score supports attribution in each of these settings.
The single-model result on Chronos-2 is invalidated by a preference on keys absent from training.
At the shared lower learning rate, Toto's single-model result remains inconclusive.
Its higher-rate run supports both scores, but this is a second setting on the same draw rather than
an independent replication or a separate entry in a cross-family tally.

\begin{table}[htbp]
\centering\small
\caption{Diagnostic checks for the newer checkpoints. Entries are two-sided unused-key or clean-training checks, except for the one-sided base-model check. A value below 0.10 blocks the corresponding attribution claim. Clean-training neutrality gates the single-model score.}
\label{tab:extensions-checks}
\begin{tabular}{lcccc}
\toprule
Checkpoint and rate & Unused keys, paired & Unused keys, single & Base model & Clean training \\
\midrule

Chronos-2, $5\!\times\!10^{-5}$ & 0.104 & 0.059 & 0.728 & 0.442 \\

TimesFM 2.5, $5\!\times\!10^{-5}$ & 0.716 & 0.959 & 0.308 & 0.954 \\

Toto 2.0, $5\!\times\!10^{-5}$ & 0.635 & 0.715 & 0.260 & 0.788 \\

Toto 2.0, $10^{-3}$ & 0.210 & 0.586 & 0.260 & 0.709 \\

\bottomrule
\end{tabular}
\end{table}

\subsection{Owner Exposure Differs from Marking Coverage}\label{app:owner-exposure-new}

Marking coverage is the fraction of an owner's eligible hosts carrying a signature.
Owner exposure is the fraction of all continuation-training batches drawn from that owner's pool.
The owner-exposure experiments reduce the owner-batch share and disable the rule that forces an owner batch every tenth step. Marking coverage remains fixed. The marked-share experiments instead reduce coverage while retaining frequent owner batches.

\begin{figure}[htbp]
\centering
\includegraphics[width=0.75\textwidth]{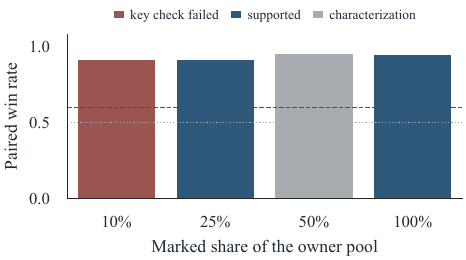}
\caption{Paired host win rates for Chronos-T5-Small as the marked fraction of the ETTm1 and weather owner pool changes. Owner-pool sampling during training is held fixed. Blue bars meet the attribution rule, red fails key isolation, and gray is characterization. Dotted and dashed guides mark chance and the win-rate criterion.}
\label{fig:envelope}
\end{figure}

\begin{table}[htbp]
\centering\small
\caption{Owner-batch exposure at $0.12\sigma$ with all eligible owner hosts marked. $W$ is host win rate. CIs resample physical clusters after averaging five seeds. The 20\% and 1\% Chronos rows are characterization without a confirmatory verdict.}
\label{tab:exposure-new}
\setlength{\tabcolsep}{4pt}
\begin{tabular}{lccclll}
\toprule
Checkpoint & Owner share & Steps & Clusters & \shortstack{Paired $W$\\{[95\% CI]}} & \shortstack{Single $W$\\{[95\% CI]}} & Reading \\
\midrule

Chronos-T5-Small & 20\% & 8,000 & 98 & 0.836 [0.792, 0.880] & 0.548 [0.487, 0.605] & Characterization \\

Chronos-T5-Small & 5\% & 8,000 & 98 & 0.740 [0.684, 0.792] & 0.496 [0.439, 0.551] & Paired only \\

Chronos-T5-Small & 1\% & 8,000 & 98 & 0.672 [0.616, 0.728] & 0.528 [0.466, 0.585] & Characterization \\

Chronos-T5-Small & 5\% & 32,000 & 98 & 0.904 [0.859, 0.942] & 0.592 [0.527, 0.655] & Paired only \\

Moirai-1.1-R-small & 5\% & 8,000 & 97 & 0.576 [0.512, 0.640] & 0.480 [0.417, 0.541] & Neither supported \\

\bottomrule
\end{tabular}
\end{table}

On Chronos-T5-Small, the paired design retains attribution at 5\% owner exposure.
Increasing training to four times as many steps strengthens the paired result, while the
single-model score still misses its win-rate criterion.
The corresponding Moirai-small experiment supports neither score.
Thus low-exposure success depends on the tested model and training recipe.
The positive mean contrast at the lowest owner exposure does not establish a confirmatory result.

\subsection{Forecasting Cost Is Measured on the Trained Models}\label{app:model-utility-new}

Data-level checks ask whether a simple forecaster suffers when its input series is marked.
The model-level experiments instead compare equal-budget continuation training with marked
and unmarked owner data.
They evaluate the resulting models on ordinary unmarked windows disjoint from every continuation-training sample.
The primary metric is scaled absolute error of the median forecast.
The reported cost is the ratio of the marked models' grand mean error to the clean models' grand
mean error, minus one.
Each marked run averages its two training roles before aggregation.
Uncertainty resamples both time clusters and training runs.

\begin{table}[htbp]
\centering\small
\caption{Model-level forecasting cost relative to unmarked continuation on time-disjoint windows. Positive values indicate higher scaled absolute error. The approximate 97.5\% CIs resample time clusters and training runs for dataset-level conclusions. Weather has fewer time clusters and a less reliable CI approximation.}
\label{tab:model-utility-new}
\begin{tabular}{lclrrcl}
\toprule
Mark & Amplitude & Dataset & Windows & Clusters & \shortstack{Cost (\%)\\{[97.5\% CI]}} & Reading \\
\midrule

Sinusoid & $0.12\sigma$ & ETTm1 & 1,519 & 49 & +11.64 [+6.73, +17.17] & Cost \\

Sinusoid & $0.12\sigma$ & weather & 881 & 15 & +8.88 [+3.06, +14.39] & Cost \\

Sinusoid & $0.06\sigma$ & ETTm1 & 1,589 & 55 & +4.64 [+1.65, +7.79] & Cost \\

Sinusoid & $0.06\sigma$ & weather & 796 & 14 & +7.69 [+2.73, +13.10] & Cost \\

Sinusoid & $0.03\sigma$ & ETTm1 & 1,701 & 55 & +3.01 [+0.76, +5.47] & Cost \\

Sinusoid & $0.03\sigma$ & weather & 1,090 & 18 & +2.22 [-0.93, +5.26] & Inconclusive \\

AR(1), $\rho=0.9$ & $0.12\sigma$ & ETTm1 & 1,519 & 49 & -0.51 [-3.11, +2.29] & Inconclusive \\

AR(1), $\rho=0.9$ & $0.12\sigma$ & weather & 881 & 15 & +8.73 [+4.67, +13.04] & Cost \\

\bottomrule
\end{tabular}
\end{table}

The original sinusoidal design has a measurable model-level cost at both amplitudes where the
initial attribution experiments supported the single-model score.
The smallest tested sinusoid has a cost on ETTm1 and an inconclusive weather result.
These amplitude studies use separate draws, so their intervals do not form a matched test of amplitude effects.

The AR(1) characterization separates the two datasets further.
On ETTm1, its primary point estimate is slightly negative, but the interval is inconclusive and
the robust contrast has the opposite sign.
Its token-level loss also rises.
On weather, the primary error cost is positive.
A matched comparison of AR(1) and sinusoid marked models finds lower AR(1) error on ETTm1,
with a ratio difference of $-10.88\%$ and 97.5\% CI $[-15.23,-6.62]\%$.
The weather difference is unresolved.
This result concerns this operating point and does not establish a generally superior signature family.

Comparing against the original checkpoint answers another question.
Continued training can improve forecasts enough that a marked model remains better than the starting
checkpoint while performing worse than equal-budget unmarked continuation.
The original sinusoid at $0.12\sigma$ illustrates this distinction on ETTm1 and weather.
ETTm2, which is excluded from continuation training, instead has higher average error under marked training
than under either comparison.
The clean continuation is therefore the relevant comparator for the incremental cost of marking.

\begin{table}[htbp]
\centering\small
\caption{Forecast-utility comparators, reported descriptively. Positive percentages indicate higher scaled absolute error of the marked models. ETTm1 and weather use primary time-disjoint windows. ETTm2 is excluded from continued training and uses its full evaluation set. Contrasts against the starting checkpoint have no interval or confirmatory verdict.}
\label{tab:model-utility-comparators-new}
\begin{tabular}{lclrr}
\toprule
Mark & Amplitude & Dataset & Marked versus clean, \% & Marked versus starting checkpoint, \% \\
\midrule
Sinusoid & $0.12\sigma$ & ETTm1 & +11.64 & -9.69 \\
Sinusoid & $0.12\sigma$ & weather & +8.88 & -4.91 \\
Sinusoid & $0.12\sigma$ & ETTm2 & +6.18 & +6.18 \\
Sinusoid & $0.06\sigma$ & ETTm1 & +4.64 & -19.14 \\
Sinusoid & $0.06\sigma$ & weather & +7.69 & -11.21 \\
Sinusoid & $0.06\sigma$ & ETTm2 & +4.24 & +1.51 \\
Sinusoid & $0.03\sigma$ & ETTm1 & +3.01 & -18.63 \\
Sinusoid & $0.03\sigma$ & weather & +2.22 & -11.37 \\
Sinusoid & $0.03\sigma$ & ETTm2 & +5.30 & +2.89 \\
AR(1), $\rho=0.9$ & $0.12\sigma$ & ETTm1 & -0.51 & -19.52 \\
AR(1), $\rho=0.9$ & $0.12\sigma$ & weather & +8.73 & -5.04 \\
AR(1), $\rho=0.9$ & $0.12\sigma$ & ETTm2 & +4.10 & +4.10 \\
\bottomrule
\end{tabular}
\end{table}

\subsection{Signature Shape and Component Count Affect Different Outcomes}\label{app:signature-sensitivity-new}

The AR(1) study replaces the sinusoid by a stationary process with coefficient 0.9,
while preserving the original hosts, candidate-key assignment, and training seeds.
It is a characterization with the original support rule applied descriptively.
Its paired win rate is 0.924 with 95\% CI $[0.887,0.957]$.
The raw single-model win rate is 0.592 with 95\% CI $[0.529,0.654]$ and misses the effect threshold.
The matched AR(1)-minus-sinusoid comparison has a paired win-rate difference whose interval includes zero,
while the raw single-model win-rate difference is negative.
This shows that the randomized design does not depend on a Fourier signature to produce an exposure signal,
without settling the broader design choice.

The component-count experiment varies Fourier component count and amplitude on a fresh shared draw.
All six cells hold the mark power fixed at their specified amplitude.
Table~\ref{tab:ncomp-new} reports the complete experiment, including failed checks.

\begin{table}[htbp]
\centering\small
\caption{Component-count experiment on Chronos-T5-Small. All cells use 250 hosts in 96 clusters and five seeds. A denotes the unused-key check and B denotes base-model neutrality. The two five-component settings support both scores. The other settings yield no attribution claim despite large raw win rates.}
\label{tab:ncomp-new}
\begin{tabular}{cccccccl}
\toprule
Components & Amplitude & Paired $W$ & Single $W$ & Paired A & Single A & B & Decision \\
\midrule

1 & $0.06\sigma$ & 0.922 & 0.706 & 0.007 & 0.015 & 0.113 & Check A failed \\

1 & $0.12\sigma$ & 0.950 & 0.738 & 0.014 & 0.024 & 0.168 & Check A failed \\

3 & $0.06\sigma$ & 0.922 & 0.610 & 0.027 & 0.028 & 0.086 & Checks A and B failed \\

3 & $0.12\sigma$ & 0.966 & 0.702 & 0.008 & 0.013 & 0.073 & Checks A and B failed \\

5 & $0.06\sigma$ & 0.922 & 0.610 & 0.909 & 0.865 & 0.275 & Both supported \\

5 & $0.12\sigma$ & 0.954 & 0.638 & 0.954 & 0.740 & 0.159 & Both supported \\

\bottomrule
\end{tabular}
\end{table}

The two previously supported three-component studies remain valid for their own draws.
Their repetition on this fresh draw fails the diagnostic checks.
Both five-component settings remain supported after correction across six comparisons.
The cells share their hosts and keys, so the failures are dependent observations.
They identify a sensitivity to the particular draw rather than a universal ordering of component counts.

Four late single-seed characterization runs complete the amplitude sweep at 8,000 steps.
With the encoder frozen, the win rates at $0.25\sigma$ and $0.50\sigma$ are 0.508 and 0.512.
With the encoder trainable, they are 0.692 and 0.716.
These exploratory results show a larger training response when encoder weights can update. They were not used to select the original operating point.

\subsection{A Calibrated Single-Model Score Is Evaluated Separately}\label{app:adjusted-single-new}

The raw single-model gap contains both a training-specific component and differences in how
hard the two candidate windows are to forecast.
The starting checkpoint supplies a reference for the latter component.
Let $g_h$ be the target model's sham-minus-training-key loss gap and $b_h$ the starting
checkpoint's gap on the same windows.
The adjusted gap is
\begin{equation}
 a_h=g_h-\widehat\beta b_h,
 \qquad
 \widehat\beta=\operatorname{clip}_{[0,1]}
 \frac{\sum_h g_h b_h}{\sum_h b_h^2}.
\end{equation}
When the denominator is zero, the coefficient is defined as zero.
The fit pools the tested hosts and contains no intercept.
Swapping the candidate-key roles changes both gaps' signs and leaves the coefficient unchanged.
This equivariance preserves the assignment-based test under the same assignment-invariance null.
The cluster bootstrap refits the coefficient in every draw.

This estimator was developed after earlier experimental scores had been inspected.
Its reanalysis of 51 replayable banked settings is exploratory and changes none of their original decisions.
The early settings also lack the base-model losses on unused keys needed for the adjusted unused-key check.
An additional two-reference form includes the clean-trained model's gap through a nonnegative
least-squares fit without an intercept.
It is a sensitivity analysis rather than a replacement chosen separately for each setting.

\begin{table}[htbp]
\centering\small
\caption{Exploratory reanalyses of the adjusted single-model score. $W$ is host win rate. CIs resample physical clusters and refit the coefficient in each draw. This retrospective adjustment lacks the full diagnostic set and does not change the original decisions.}
\label{tab:adjusted-single-new}
\begin{tabular}{lccc}
\toprule
Setting & Raw single $W$ & \shortstack{Adjusted $W$\\{[95\% CI]}} & Fitted coefficient \\
\midrule

Chronos small, original & 0.680 & 0.740 [0.685, 0.797] & 0.784 \\

Chronos small, $0.06\sigma$ & 0.608 & 0.716 [0.642, 0.770] & 0.679 \\

Chronos small, 5\% owner & 0.496 & 0.564 [0.508, 0.624] & 0.885 \\

Chronos small, 5\% owner, 32,000 steps & 0.592 & 0.680 [0.623, 0.743] & 0.792 \\

Moirai small, 5\% owner & 0.480 & 0.452 [0.395, 0.518] & 0.328 \\

Chronos small, AR(1) $0.12\sigma$ & 0.592 & 0.720 [0.656, 0.782] & 0.924 \\

Chronos-2 & 0.648 & 0.648 [0.563, 0.708] & 0.148 \\

TimesFM 2.5 & 0.856 & 0.856 [0.794, 0.892] & 0.181 \\

Toto 2.0, $5\times10^{-5}$ & 0.524 & 0.512 [0.449, 0.578] & 0.457 \\

\bottomrule
\end{tabular}
\end{table}

Null simulations using clean-trained models and fresh candidate assignments yielded rejection
frequencies from 0.0080 to 0.0125 at a nominal 0.01 level.
Their Monte Carlo standard error was about 0.0016.
A separate interval simulation found better coverage when the fitted coefficient was recomputed inside each bootstrap draw.
These checks support the chosen computation on the tested arrays.
They do not turn the retrospective reanalyses into confirmatory tests.

\subsection{Mark Design Selection}\label{app:grid-selection-new}

The design-selection study compares 11 signature constructions, three amplitudes,
and two embedding rules on one shared Chronos-T5-Small pipeline.
The constructions are sinusoids with one, three, or five components,
AR(1) processes with coefficients 0.5 or 0.9, white noise,
pseudonoise with chip lengths one or four, band-limited noise, sparse spikes, and one level step.
The span rule marks the continuous host span.
The mask rule leaves runs of eight or more exactly equal samples unmarked.
It recenters the signature on the retained samples, sets the masked samples to zero, and scales by the
standard deviation of the full host span.
It does not renormalize the remaining signature energy.
Each cell uses the same 250 hosts, 97 physical time clusters, candidate assignments, and five seeds.
The full grid is selection data and has no attribution verdict.

Eligibility requires the paired score to meet its statistical thresholds, including a win rate of at
least 0.60 and a lower win-rate confidence bound above 0.50.
The adjusted single-model score must have a lower win-rate confidence bound of at least 0.60.
Both scores must pass the 0.01 statistical threshold.
Three selection checks must also pass at 0.01: the paired unused-key check, the adjusted unused-key
check pooled across two fresh key sets, and adjusted clean-training neutrality.
Base-model neutrality is reported and does not gate grid eligibility.
Both primary datasets must have computable cost on the shared cost-cluster sets.
Among eligible cells, the rule first minimizes the larger of the two datasets' upper cost bounds.
It treats designs within 2.5 percentage points of this minimum as tied on cost,
then selects the largest lower confidence bound for the adjusted win rate.
Fresh confirmation is required to apply the full confirmation rule and estimate the selected design's performance.

\begin{table}[htbp]
\centering\small
\caption{Selected and original designs in the Chronos-T5-Small search. CIs resample physical clusters for adjusted host win rate $W$, and both time clusters and runs for cost. Costs are relative to clean continuation. $U$ is the larger upper endpoint of the two 95\% cost CIs. All entries are design-selection results.}
\label{tab:grid-selected}
\setlength{\tabcolsep}{4.5pt}
\begin{tabular}{lccccc}
\toprule
Design & Paired $W$ & \shortstack{Adjusted $W$\\{[95\% CI]}} & \shortstack{ETTm1 cost (\%)\\{[95\% CI]}} & \shortstack{Weather cost (\%)\\{[95\% CI]}} & $U$ (\%) \\
\midrule

AR(1) 0.9, $0.06\sigma$, mask & 0.882 & 0.714 [0.648, 0.764] & -0.16 [-1.97, +1.68] & +1.44 [-0.58, +3.49] & 3.49 \\

3 sinusoids, $0.12\sigma$, span & 0.948 & 0.740 [0.685, 0.797] & +11.64 [+7.30, +16.42] & +8.88 [+3.97, +13.63] & 16.42 \\

\bottomrule
\end{tabular}
\end{table}

Thirty cells are eligible.
Table~\ref{tab:grid-selected} identifies the selected masked AR(1) design.
The original sinusoidal design remains eligible but lies outside the selected cost band.
The smallest upper cost bound belongs to the masked step design.
It loses to the selected AR(1) design on the attribution tie-break.
The selected cell's raw single-model win rate is 0.598, which also illustrates why the
adjusted and raw scores must be named separately.

Table~\ref{tab:grid-contrasts} reports the six planned comparisons.
These comparisons average across signature constructions.
They support a lower worst-dataset cost under the mask and a higher win rate at larger amplitude.
They do not establish that one signature family is better than another.

\begin{table}[htbp]
\centering\small
\caption{Grid comparisons with Holm correction across six comparisons. Rule contrasts are mask minus span. Amplitude contrasts are $0.12\sigma$ minus $0.03\sigma$. Win differences are percentage points. Cost contrasts compare the larger dataset cost in each resampled draw.}
\label{tab:grid-contrasts}
\begin{tabular}{llrrc}
\toprule
Outcome & Contrast & Difference, points & Holm $p$ & Reject at 0.05 \\
\midrule

Adjusted win rate & Mask minus span & -0.62 & 0.2700 & No \\

Adjusted win rate & Larger minus smaller amplitude & +4.65 & 0.0040 & Yes \\

Paired win rate & Mask minus span & -1.52 & 0.0180 & Yes \\

Paired win rate & Larger minus smaller amplitude & +7.61 & 0.0025 & Yes \\

Worst dataset cost & Mask minus span & -4.64 & 0.0006 & Yes \\

Worst dataset cost & Larger minus smaller amplitude & +2.25 & 0.0692 & No \\

\bottomrule
\end{tabular}
\end{table}

\begingroup
\small
\setlength{\tabcolsep}{5pt}
\begin{longtable}{lclccrc}
\caption{All 66 Chronos-T5-Small design-selection cells. $W$ is host win rate. Adjusted-score CIs resample physical clusters. $U$ is the larger upper endpoint of the two 95\% cost CIs for ETTm1 and weather, obtained by resampling time clusters and training runs. Eligibility uses unrounded values, and the asterisk marks the selected cell. All cells share hosts and are dependent comparisons.}\label{tab:grid-all}\\
\toprule
Signature & Amplitude & Rule & Paired $W$ & \shortstack{Adjusted $W$\\{[95\% CI]}} & $U$ (\%) & Eligible \\
\midrule
\endfirsthead
\multicolumn{7}{l}{\textit{Table \thetable\ continued}}\\
\toprule
Signature & Amplitude & Rule & Paired $W$ & \shortstack{Adjusted $W$\\{[95\% CI]}} & $U$ (\%) & Eligible \\
\midrule
\endhead
\midrule\multicolumn{7}{r}{\textit{Continued on next page}}\\
\endfoot
\bottomrule
\endlastfoot

Sinusoid, 1 component & $0.03\sigma$ & Span & 0.882 & 0.654 [0.591, 0.710] & 7.82 & No \\

Sinusoid, 1 component & $0.03\sigma$ & Mask & 0.852 & 0.656 [0.594, 0.717] & 4.16 & No \\

Sinusoid, 1 component & $0.06\sigma$ & Span & 0.894 & 0.706 [0.647, 0.756] & 16.62 & Yes \\

Sinusoid, 1 component & $0.06\sigma$ & Mask & 0.904 & 0.688 [0.643, 0.748] & 5.10 & Yes \\

Sinusoid, 1 component & $0.12\sigma$ & Span & 0.906 & 0.722 [0.661, 0.779] & 11.25 & Yes \\

Sinusoid, 1 component & $0.12\sigma$ & Mask & 0.904 & 0.688 [0.629, 0.753] & 8.27 & Yes \\

Sinusoid, 3 components & $0.03\sigma$ & Span & 0.844 & 0.672 [0.609, 0.737] & 8.66 & Yes \\

Sinusoid, 3 components & $0.03\sigma$ & Mask & 0.838 & 0.614 [0.558, 0.686] & 3.22 & No \\

Sinusoid, 3 components & $0.06\sigma$ & Span & 0.906 & 0.714 [0.649, 0.767] & 10.95 & Yes \\

Sinusoid, 3 components & $0.06\sigma$ & Mask & 0.916 & 0.708 [0.629, 0.753] & 7.13 & Yes \\

Sinusoid, 3 components & $0.12\sigma$ & Span & 0.948 & 0.740 [0.685, 0.797] & 16.42 & Yes \\

Sinusoid, 3 components & $0.12\sigma$ & Mask & 0.942 & 0.762 [0.703, 0.813] & 12.94 & Yes \\

Sinusoid, 5 components & $0.03\sigma$ & Span & 0.852 & 0.656 [0.603, 0.719] & 8.95 & Yes \\

Sinusoid, 5 components & $0.03\sigma$ & Mask & 0.846 & 0.622 [0.562, 0.691] & 3.95 & No \\

Sinusoid, 5 components & $0.06\sigma$ & Span & 0.902 & 0.686 [0.636, 0.741] & 10.50 & Yes \\

Sinusoid, 5 components & $0.06\sigma$ & Mask & 0.900 & 0.672 [0.600, 0.724] & 6.47 & No \\

Sinusoid, 5 components & $0.12\sigma$ & Span & 0.960 & 0.708 [0.651, 0.775] & 14.62 & Yes \\

Sinusoid, 5 components & $0.12\sigma$ & Mask & 0.934 & 0.702 [0.639, 0.762] & 12.81 & Yes \\

AR(1), $\rho=0.5$ & $0.03\sigma$ & Span & 0.884 & 0.644 [0.595, 0.700] & 13.32 & No \\

AR(1), $\rho=0.5$ & $0.03\sigma$ & Mask & 0.846 & 0.606 [0.549, 0.660] & 3.41 & No \\

AR(1), $\rho=0.5$ & $0.06\sigma$ & Span & 0.902 & 0.666 [0.601, 0.728] & 13.39 & Yes \\

AR(1), $\rho=0.5$ & $0.06\sigma$ & Mask & 0.888 & 0.652 [0.590, 0.713] & 5.61 & No \\

AR(1), $\rho=0.5$ & $0.12\sigma$ & Span & 0.940 & 0.728 [0.667, 0.786] & 13.11 & Yes \\

AR(1), $\rho=0.5$ & $0.12\sigma$ & Mask & 0.914 & 0.682 [0.630, 0.753] & 9.63 & Yes \\

AR(1), $\rho=0.9$ & $0.03\sigma$ & Span & 0.816 & 0.624 [0.569, 0.695] & 15.83 & No \\

AR(1), $\rho=0.9$ & $0.03\sigma$ & Mask & 0.802 & 0.658 [0.586, 0.712] & 2.26 & No \\

AR(1), $\rho=0.9$ & $0.06\sigma$ & Span & 0.892 & 0.748 [0.686, 0.801] & 14.41 & Yes \\

AR(1), $\rho=0.9$* & $0.06\sigma$ & Mask & 0.882 & 0.714 [0.648, 0.764] & 3.49 & Yes \\

AR(1), $\rho=0.9$ & $0.12\sigma$ & Span & 0.924 & 0.720 [0.656, 0.782] & 12.40 & Yes \\

AR(1), $\rho=0.9$ & $0.12\sigma$ & Mask & 0.922 & 0.686 [0.623, 0.742] & 5.49 & Yes \\

White noise & $0.03\sigma$ & Span & 0.880 & 0.664 [0.598, 0.727] & 16.40 & No \\

White noise & $0.03\sigma$ & Mask & 0.866 & 0.646 [0.585, 0.714] & 3.81 & No \\

White noise & $0.06\sigma$ & Span & 0.922 & 0.674 [0.598, 0.731] & 12.60 & No \\

White noise & $0.06\sigma$ & Mask & 0.904 & 0.660 [0.583, 0.715] & 8.54 & No \\

White noise & $0.12\sigma$ & Span & 0.940 & 0.660 [0.602, 0.717] & 14.56 & Yes \\

White noise & $0.12\sigma$ & Mask & 0.906 & 0.682 [0.628, 0.741] & 14.27 & Yes \\

Pseudonoise, chip 1 & $0.03\sigma$ & Span & 0.864 & 0.580 [0.515, 0.657] & 13.04 & No \\

Pseudonoise, chip 1 & $0.03\sigma$ & Mask & 0.834 & 0.682 [0.622, 0.732] & 3.70 & Yes \\

Pseudonoise, chip 1 & $0.06\sigma$ & Span & 0.906 & 0.658 [0.577, 0.723] & 10.99 & No \\

Pseudonoise, chip 1 & $0.06\sigma$ & Mask & 0.916 & 0.708 [0.643, 0.758] & 7.35 & Yes \\

Pseudonoise, chip 1 & $0.12\sigma$ & Span & 0.956 & 0.712 [0.653, 0.768] & 18.69 & Yes \\

Pseudonoise, chip 1 & $0.12\sigma$ & Mask & 0.926 & 0.730 [0.681, 0.784] & 16.72 & Yes \\

Pseudonoise, chip 4 & $0.03\sigma$ & Span & 0.850 & 0.618 [0.550, 0.690] & 25.33 & No \\

Pseudonoise, chip 4 & $0.03\sigma$ & Mask & 0.850 & 0.642 [0.583, 0.700] & 2.34 & No \\

Pseudonoise, chip 4 & $0.06\sigma$ & Span & 0.880 & 0.636 [0.573, 0.704] & 16.81 & No \\

Pseudonoise, chip 4 & $0.06\sigma$ & Mask & 0.874 & 0.650 [0.586, 0.722] & 3.76 & No \\

Pseudonoise, chip 4 & $0.12\sigma$ & Span & 0.920 & 0.648 [0.595, 0.722] & 9.69 & No \\

Pseudonoise, chip 4 & $0.12\sigma$ & Mask & 0.894 & 0.658 [0.592, 0.713] & 6.37 & No \\

Band-limited noise & $0.03\sigma$ & Span & 0.860 & 0.700 [0.642, 0.750] & 18.58 & Yes \\

Band-limited noise & $0.03\sigma$ & Mask & 0.850 & 0.678 [0.623, 0.730] & 4.41 & Yes \\

Band-limited noise & $0.06\sigma$ & Span & 0.918 & 0.682 [0.604, 0.730] & 13.16 & No \\

Band-limited noise & $0.06\sigma$ & Mask & 0.912 & 0.644 [0.579, 0.714] & 7.98 & No \\

Band-limited noise & $0.12\sigma$ & Span & 0.956 & 0.688 [0.622, 0.752] & 15.17 & Yes \\

Band-limited noise & $0.12\sigma$ & Mask & 0.918 & 0.658 [0.584, 0.725] & 13.27 & No \\

Sparse spikes & $0.03\sigma$ & Span & 0.854 & 0.618 [0.558, 0.677] & 2.58 & No \\

Sparse spikes & $0.03\sigma$ & Mask & 0.850 & 0.634 [0.572, 0.695] & 2.34 & No \\

Sparse spikes & $0.06\sigma$ & Span & 0.924 & 0.604 [0.545, 0.677] & 3.57 & No \\

Sparse spikes & $0.06\sigma$ & Mask & 0.888 & 0.592 [0.536, 0.670] & 3.08 & No \\

Sparse spikes & $0.12\sigma$ & Span & 0.920 & 0.656 [0.586, 0.716] & 4.85 & No \\

Sparse spikes & $0.12\sigma$ & Mask & 0.908 & 0.608 [0.552, 0.689] & 3.98 & No \\

Level step & $0.03\sigma$ & Span & 0.740 & 0.640 [0.577, 0.712] & 6.08 & No \\

Level step & $0.03\sigma$ & Mask & 0.706 & 0.622 [0.558, 0.680] & 2.02 & No \\

Level step & $0.06\sigma$ & Span & 0.770 & 0.630 [0.547, 0.682] & 4.17 & No \\

Level step & $0.06\sigma$ & Mask & 0.772 & 0.628 [0.562, 0.684] & 1.93 & No \\

Level step & $0.12\sigma$ & Span & 0.828 & 0.648 [0.589, 0.711] & 4.02 & No \\

Level step & $0.12\sigma$ & Mask & 0.774 & 0.666 [0.610, 0.727] & 1.90 & Yes \\

\end{longtable}
\endgroup

The grid also measures key-blind detectability and survival under transformations.
Unrounded dense marks change the frequency of exactly equal neighboring observations,
providing a simple release-format cue.
This behavior prevents a claim of stealth from the present release format.
Rounding and masking reduce some cues but have not yet supplied a freshly confirmed complete attribution result.
A release-format pilot and confirmation on fresh hosts, keys, and seeds remain pending.
The ranking has not been confirmed on a second model family.

\begingroup
\setlength{\floatsep}{6pt plus 2pt minus 2pt}
\setlength{\textfloatsep}{10pt plus 2pt minus 2pt}
\setlength{\intextsep}{6pt plus 2pt minus 2pt}
\subsection{Unmarked Baselines Can Detect Controlled Training Exposure}\label{app:nomark-new}

The observational benchmark audit does not establish that exposure is undetectable without a signature.
A separate unmarked continuation experiment supplies known exposure and stronger control over the comparison.
Its model-versus-base loss improvement distinguishes trained hosts from matched nonmembers,
while the starting checkpoint and a time-position baseline remain near chance.
A randomized half-release experiment tests whether its released subset receives greater improvement.
The two comparisons answer different questions from discrimination between two candidate signature keys.

\begin{table}[htbp]
\centering\small
\caption{Unmarked controlled exposure on Chronos-T5-Small. Matched-member rows report AUROC, and half-release rows report host win rate. CIs resample physical clusters. Results describe one host pool with known continuation exposure.}
\label{tab:nomark-new}
\begin{tabular}{llc}
\toprule
Comparison & Score or assignment unit & Result [95\% CI] \\
\midrule
Matched member versus nonmember & Model-versus-base improvement, AUROC & 0.684 [0.643, 0.727] \\
Matched member versus nonmember & Starting checkpoint only, AUROC & 0.497 [0.473, 0.520] \\
Matched member versus nonmember & Time-position baseline, AUROC & 0.493 [0.482, 0.503] \\
Randomized half release & Cluster-assigned, within-series centered win & 0.788 [0.736, 0.839] \\
Randomized half release & Host-assigned, within-series centered win & 0.744 [0.692, 0.796] \\
\bottomrule
\end{tabular}
\end{table}

An exploratory dataset-inference analysis uses eight fixed features and a logistic rule.
The features summarize target and base losses, extreme token losses, noise response,
forecast errors, and a loss contrast with the other assignment group.
Clusters are split into two halves.
The rule fitted on either half scores only the other half, and the two directions are both reported.
The primary test combines the directional values as twice their minimum, capped at one.
The pooled win rate gives each host one held-out prediction.
The pooled statistic is not assigned an exact sign-flip probability because the two fitted rules share training information through cross-fitting.

\begin{table}[htbp]
\centering\small
\caption{Exploratory dataset inference on the unmarked randomized half release. Both rules use the same two cluster halves. CIs for pooled host win rate $W$ resample physical clusters. The primary $p$ combines held-out directional tests, while the pooled statistic has no exact test.}
\label{tab:nomark-crossfit-new}
\begin{tabular}{llcccc}
\toprule
Assignment unit & Rule & Half 1 to 2 $W$ & Half 2 to 1 $W$ & \shortstack{Pooled $W$\\{[95\% CI]}} & Primary $p$ \\
\midrule
Cluster & Eight features & 0.723 & 0.748 & 0.736 [0.684, 0.789] & 0.0002 \\
Cluster & One feature & 0.681 & 0.702 & 0.692 [0.637, 0.751] & 0.0002 \\
Host & Eight features & 0.765 & 0.779 & 0.772 [0.721, 0.822] & 0.0002 \\
Host & One feature & 0.782 & 0.763 & 0.772 [0.720, 0.824] & 0.0002 \\
\bottomrule
\end{tabular}
\end{table}

Controlled training exposure leaves a detectable unmarked signal in this setting. This result concerns exposure to unmarked hosts rather than preference between assigned keys.
These unmarked exposure tests do not establish superiority of TimeCanary over antithetic-key, forecast-only, or extra-key ranking rules.

\subsection{Reference Mismatch Tests the Scope of Paired Cancellation}\label{app:reference-mismatch-new}

The paired statistic cancels a difference in candidate-key difficulty shared additively by two models.
That statement requires a matched reference with the intended opposite-key training role.
An exploratory reanalysis recombines banked runs to examine deviations from the match.
Changing the reference seed preserves the study-level seed average exactly because it only reorders summed terms.
Individual target-reference pairs are more variable.
Across 25 studies, every off-diagonal seed pair meets the statistical thresholds in 23,
and every such pair also clears the unused-key check in 16.
These are descriptive recombinations rather than new independently trained studies.

\begin{table}[htbp]
\centering\small
\caption{Training-length mismatch for Chronos-T5-Small at 5\% owner exposure. Rows recombine the same banked target and reference pools. CIs for host win rate $W$ resample physical clusters.}
\label{tab:ref-mismatch-new}
\begin{tabular}{rrccc}
\toprule
Target steps & Reference steps & \shortstack{Paired $W$\\{[95\% CI]}} & Mean gap & Unused-key $p$ \\
\midrule
8,000 & 8,000 & 0.740 [0.684, 0.792] & +0.0188 & 0.730 \\
32,000 & 32,000 & 0.904 [0.859, 0.942] & +0.0706 & 0.687 \\
32,000 & 8,000 & 0.724 [0.656, 0.784] & +0.0398 & 0.652 \\
8,000 & 32,000 & 0.724 [0.667, 0.781] & +0.0495 & 0.755 \\
\bottomrule
\end{tabular}
\end{table}

A more direct failure example substitutes a clean-trained target while retaining an opposite-key-trained reference.
The resulting contrast crosses the statistical thresholds in 22 of 25 recombinations.
This count is not a fully checked attribution decision, but it shows why a positive paired contrast
alone cannot establish that an arbitrary target saw the released data.
The reference's own exposure can contribute to that contrast.
Background-corpus mismatch has not been tested.
The paired results concern controlled attribution under the two-role training design.
\endgroup

\end{document}